\documentclass[10pt,twocolumn,letterpaper]{article}

\usepackage[pagenumbers]{cvpr}

\usepackage{multirow}
\usepackage{cuted}
\usepackage{caption}

\newcommand{\method}{\textit{FireWatch}}
\newcommand{\dataset}{\textup{\textsc{MPEFire}}}
\newcommand{\datasetPrev}{\textup{\textsc{MPCFire}}}
\newcommand{\survmodel}{STS-LH}      %
\newcommand{\neuralmodel}{FireWatch-NO}%

\newlength{\fwkeepbls}

\definecolor{cvprblue}{rgb}{0.21,0.49,0.74}
\usepackage[pagebackref,breaklinks,colorlinks,allcolors=cvprblue]{hyperref}

\title{FireWatch: Dense Spatiotemporal Survival Prediction of Wildfires}

\author{Niklas Christoph Koser$^{1}$ \qquad Patryk Bartkowiak$^{2}$ \qquad Helge Wrede$^{1}$\\
Enrico Ronchi$^{3}$ \qquad Wojtek Pa{\l}ubicki$^{2}$ \qquad S{\"o}ren Pirk$^{1}$\\[4pt]
{\normalsize $^{1}$Kiel University, Germany \qquad $^{2}$Adam Mickiewicz University, Poland \qquad $^{3}$Lund University, Sweden}
}

\begin{document}
\maketitle
\begin{strip}
\centering
  \includegraphics[width=\linewidth]{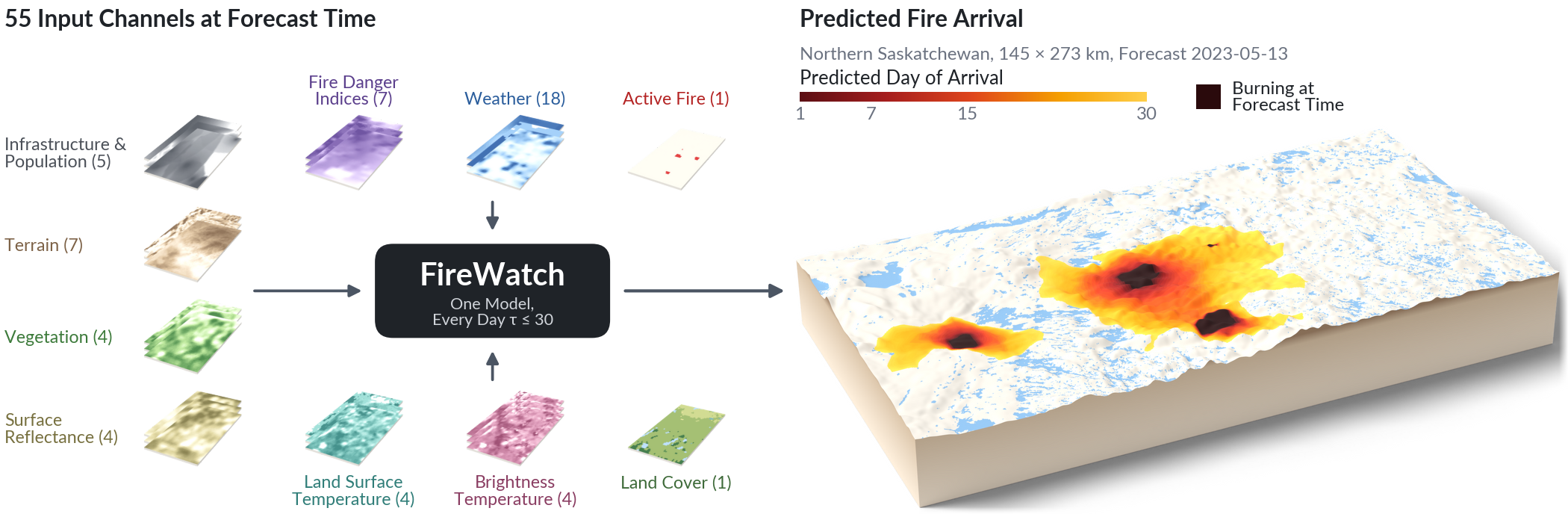}%
\captionsetup{hypcap=false}
\captionof{figure}{\method{} maps the 55 input channels at forecast time to the predicted fire arrival day at every location over the next 30 days, with one model and no weather after the forecast day. The arrival day is the first day $\tau$ on which at least half of 100 Monte Carlo paths reach the location. The region (northern Saskatchewan, 145\,km E--W, 273\,km N--S) is the fire complex of \cref{fig:firemap}, forecast on 13 May 2023.
}
\captionsetup{hypcap=true}
\label{fig:teaser}
\end{strip}

\begin{abstract}
Wildfire preparedness depends on knowing where fire may arrive and how that risk accumulates over days to weeks. We formulate wildfire forecasting as a dense, discrete-time survival prediction task. Our model, FireWatch, uses a spatiotemporal transformer with a neural operator head and a survival loss trained on Earth observation data. This lets us predict the probability of first active-fire detection for each pixel and image patch on each forecast day. The daily hazard value combines local ignition risk with contributions from burning neighbors through a wind-oriented kernel that follows a weather forecast of the coming days. On held-out years of the Canadian FireMPC benchmark, our architecture achieves patch-level precision--recall AUCs of 0.659 for different future time steps, which outperform the baseline (0.575). Additionally, we expand the original benchmark dataset with observations from Europe and also show that our model achieves higher accuracy when adding GEFSv12 weather forecast data. FireWatch, as a single model, can provide cumulative fire-risk maps across varying forecast horizons while outperforming all FireMPC metrics. Code and data will be released.
\end{abstract}

\section{Introduction}
\label{sec:intro}

Fire weather has become more frequent and more severe across much of the globe over the past four decades~\cite{jones2022global,Jolly2015}, and the number of extreme wildfires has more than doubled between 2003 and 2023~\cite{cunningham2024increasing}. Recent fire seasons showed the consequences. The record-breaking 2023 fire season in Canada, for instance, involved 15 million burned hectares, more than twice the previous national record, and released 647\,Tg of carbon~\cite{nrcan2026canadas,jain2024drivers,byrne2024carbon}, while the European Union recorded more than 500{,}000 burned hectares~\cite{sanmiguelayanz2024forest}. 

Wildfire management requires sustained investment in prevention and preparation for fires that do occur. In many fire-prone countries, spending on suppression exceeds spending on risk prevention, which includes measures such as prescribed burning to reduce fuel loads~\cite{oecd2023taming}. For near-term preparedness, fire agencies need to decide where to position crews and aircraft and when to prepare for evacuations~\cite{taylor2013wildfire}. These decisions call for forecasts that estimate, at each location, the probability that fire will arrive within days or weeks.

Wildfire spread models range from empirical and semi-empirical models to physics-based simulations, with different computational demands across spatial and temporal scales~\cite{sullivan2009physical,sullivan2009empirical}. Computational fluid dynamics (CFD) models can resolve interactions among airflow, terrain, and fire spread at fine scales, but at a higher computational cost than empirical models~\cite{hayajneh2026wind}. Operational tools such as FARSITE~\cite{finney1998farsite} and Prometheus~\cite{tymstra2010prometheus} use empirical or semi-empirical spread-rate relationships to simulate fire growth across landscapes. Reaction--diffusion models represent heat transport and ignition as fuel heats up~\cite{asensio2002wildland,mandel2008wildland}, while cellular automata propagate fire through local rules that govern when a cell starts burning~\cite{alexandridis2008cellular}.

Wildfire forecasting benchmarks for the Mediterranean, Canada, and the entire globe bring together satellite fire detections, weather reanalyses, vegetation, and topography in Earth observation datacubes~\cite{giglio2016collection,hersbach2020era5,kondylatos2023mesogeos,mpcfire2025,karasante2025seasfire}. Temporal and spatiotemporal networks use sequences of these data to produce daily maps of fire danger~\cite{kondylatos2022wildfire,kondylatos2025uncertainty}. Existing approaches train one network per forecast horizon, so that a 10-day forecast gives the probability of fire on day 10~\cite{kondylatos2025uncertainty}.  This leaves the intervening days uncovered. Furthermore, even with a daily prediction, estimating the probability of at least one fire detection within 30 days requires accounting for dependencies across days.

We introduce \method{}, a single time-to-event model that estimates the cumulative fire probability at each forecast horizon.
We formulate wildfire forecasting as a spatial survival-analysis problem~\cite {klein2003survival} -- at each location, the target is the time until the first active-fire detection after the forecast is made. This formulation allows our model to estimate the probability of detection within any forecast horizon, from the next day to several weeks ahead. Our model builds these probabilities from the daily hazard, the chance of a first detection on each forecast day, given that none has occurred so far. 
Locations with no detection still contribute to training through the period they were observed and are treated as right-censored.
To capture the effect of spot fires~\cite{koo2010firebrands}, we explicitly model spatial dependencies with a neural operator head on top of a spatiotemporal transformer that encodes the preceding 30 days of Earth observation data. At each pixel, the daily hazard combines local ignition risk with contributions from burning pixels in the surrounding window, weighted by a wind-oriented kernel. The kernel combines a diffusion-like Gaussian with a learned Fourier correction whose coefficients are conditioned on wind and fire weather. We train the encoder, hazard model, and kernel jointly using a survival loss based on observed first-detection times and right-censored observations. \method{} produces survival curves for individual pixels and image patches and generates maps of new-fire probability by simulating spread forward in time.
We evaluate \method{} on the recently proposed pan-Canadian FireMPC benchmark~\cite{mpcfire2025} with forecast horizons of 1, 7, 15, and 30 days. Averaged over these horizons, a single network of our model reaches a patch-level PR-AUC of 0.659 with the neural operator head and 0.653 without it, while our reimplementation of the benchmark's 3D U-Net reaches 0.575 with one network per horizon. With the GEFSv12 weather forecast, our model reaches 0.668, and its new-fire maps match the new burned area more closely than a distance buffer around the current fire. As the benchmark holds one fire sample per two samples without fire, we also evaluate the complete survival curves at random locations and days of the test years, where fire is as rare as in reality.
Extending \datasetPrev{}, which covers the whole of Canada, we introduce a multi-source pan-European
dataset (\dataset{}) -- a datacube with the same structure of 55 channels, on which we repeat the
evaluation.
In summary, this paper contributes:

(1) a formulation of wildfire forecasting as dense survival prediction, in which one model predicts the time to the next fire for every pixel and image patch at all forecast horizons;
(2) \method{}, a spatiotemporal transformer for Earth observation data in two variants, the survival variant spatiotemporal transformer with a logistic-hazard head (\survmodel{}) and, as our main contribution, \neuralmodel{} with a neural operator head and a weather-conditioned Fourier kernel;
(3) \dataset{}, a datacube for Europe that extends the original \datasetPrev{} datacube;
(4) an evaluation on \datasetPrev{} and \dataset{} under the published protocol and at natural fire prevalence, against fire-danger indices, statistical occurrence and spread models, cellular automata, per-horizon networks and alternative survival models.

\section{Related Work}
\label{sec:related}

\textbf{Deep Learning for Wildfire Forecasting.}
Learning-based fire forecasting builds on datacubes that align satellite fire observations with
their drivers.
Regional datacubes cover Greece and the Mediterranean~\cite{prapas2021deep,kondylatos2023mesogeos} and Canada at daily resolution~\cite{mpcfire2025,xu2026bcwildfire} or at 100\,m in 8-day windows~\cite{porta2026canadafiresat}, whereas global datacubes use 8-day steps on a $0.25^\circ$ grid~\cite{prapas2022global,karasante2025seasfire}.
The models trained on these datacubes range from random forests and ConvLSTMs~\cite{prapas2021deep,kondylatos2022wildfire} to graph neural networks~\cite{michail2025firecastnet} and vision transformers that add coarse global fields and climate indices~\cite{prapas2023televit}, and a related vision--language model generates risk rasters from Sentinel-2 imagery and climate data~\cite{markov2026firescope}.
Related tasks segment the next-day fire mask around an active fire~\cite{huot2022ndws,gerard2023wildfirespreadts,lahrichi2026wstsplus}, and operational systems combine weather forecasts with fuel information into a daily global probability of fire~\cite{mcnorton2024global,digiuseppe2025global}.
All of these approaches define the target at one fixed time, and occurrence forecasts train a separate network for each forecast horizon~\cite{kondylatos2025uncertainty}. Our formulation keeps the datacube input and replaces this target with a survival curve over all forecast horizons.

\begin{figure*}[t]
  \centering
    \includegraphics[width=\linewidth]{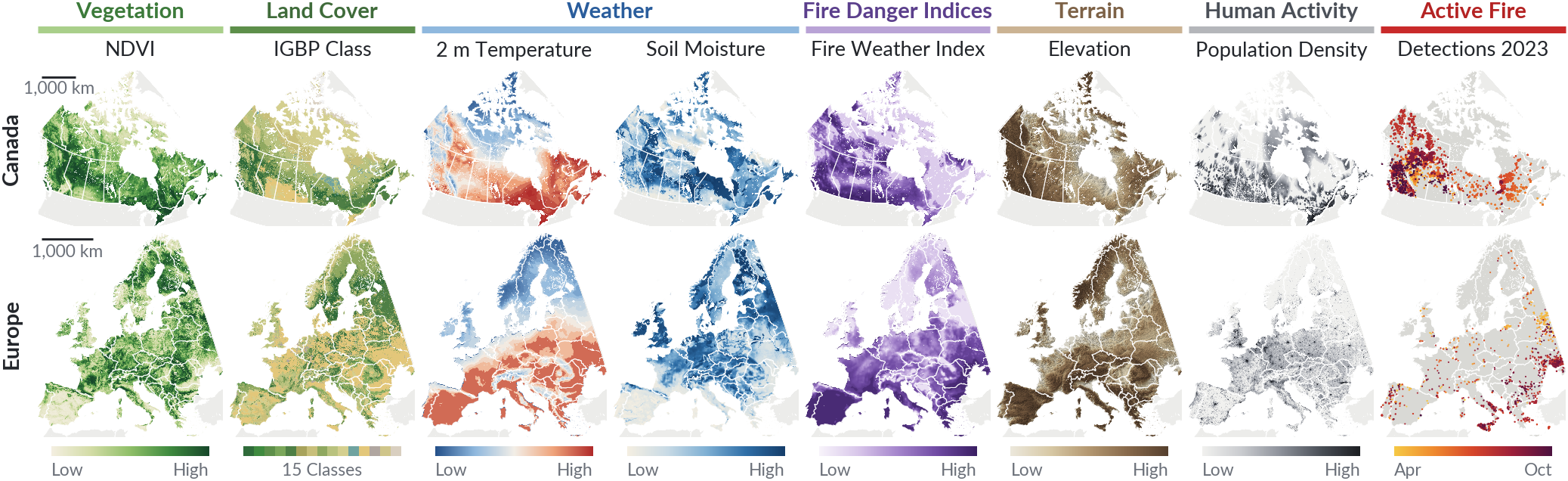}
    \vspace{-5mm}
  \caption{Seven of the 55 input channels for Canada (top) and Europe (\dataset{}, bottom) on
  20 August 2023, and the MODIS fire detections of the 2023 season, colored by date. Colors show
  per-region quantiles; grey marks land outside the region. Equal-area projections, with a
  different scale in each row (bars: 1{,}000\,km).}
  \label{fig:inputs}
  \vspace{-4mm}
\end{figure*}

\textbf{Survival Analysis and Spatial Dependence.}
Deep survival models parameterize proportional hazards~\cite{katzman2018deepsurv,kvamme2019timetoevent}, discrete-time hazards~\cite{gensheimer2019scalable,kvamme2021continuous}, event-time distributions~\cite{lee2018deephit} or transformation models~\cite{campanella2025flexible} with neural networks~\cite{wiegrebe2024deep}. In computer vision, such models predict patient outcomes from whole-slide images~\cite{chen2021mcat,jaume2024modeling} and serial chest radiographs~\cite{shu2021deep}, with one curve per independent patient. Fire science applies survival analysis to fire-return intervals~\cite{johnson1994fire,polakow1999modelling}, to the control time and size of fires~\cite{morin2015survival,tremblay2018survival} and to the holdover time of lightning ignitions~\cite{moris2024survival}, while occurrence models predict the daily probability of fire in the cells of a spatial grid~\cite{preisler2004probability,nadeem2020mesoscale,woolford2021ontario}. Dependence between events in space and time is the domain of point processes: space--time point-process models describe fire occurrence~\cite{peng2005spacetime,xu2011point}, self-exciting and neural variants let past events raise the intensity nearby~\cite{reinhart2018review,chen2021neural}, and endemic--epidemic models add infection pressure from neighbors to a local rate~\cite{meyer2017spatiotemporal}.
The hazard formulation of our models follows the same decomposition into a local term and a term for burning neighbors, but a deep network predicts both terms densely from Earth observation rasters.\\
\noindent\textbf{Physical Models of Fire Spread.}
Semi-empirical models compute the rate of spread from fuel, moisture, wind, and slope~\cite{rothermel1972mathematical} and propagate the fire perimeter across a landscape~\cite{finney1998farsite}.
Reaction--diffusion models describe heat transfer by diffusion and wind~\cite{asensio2002wildland} and couple it with fuel consumption~\cite{mandel2008wildland}, and cellular automata replace the equations with local transition probabilities that depend on vegetation, wind and terrain~\cite{alexandridis2008cellular}; Sullivan~\cite{sullivan2009wildland3} reviews both families. Recent work makes such models differentiable so that gradient descent can fit their parameters.
PyTorchFire~\cite{xia2025pytorchfire} calibrates the global parameters of a cellular automaton to the daily observed burned area of individual fires, JaxWildfire~\cite{cakir2025jaxwildfire} provides a GPU simulator with gradient-based calibration, physics-informed networks solve the level-set front-propagation equation with data assimilation~\cite{dabrowski2023bayesian} and estimate the coefficients of advection--dispersion--reaction equations~\cite{vogiatzoglou2025physics}, and neural-parameterized cellular automata predict spatially varying spread parameters with a convolutional network shared across six fires~\cite{zhenirovskyy2026neural}. All of these methods start from a known ignition and are fitted or evaluated on a small number of fires.
Our model adopts their transport of fire from burning neighbors but learns it as a spread kernel, jointly with an ignition hazard, from all fires of a continental datacube.

\noindent\textbf{Physical Processes in Deep Networks.}
Embedding a physical process in a trainable network is an established idea in computer vision: trainable reaction--diffusion models restore images by unrolling diffusion steps with learned filters and nonlinearities~\cite{chen2015learning,chen2017trainable}. In forecasting, de B\'ezenac \etal~\cite{debezenac2018deep} transport sea surface temperature with a learned advection--diffusion step, PhyDNet~\cite{leguen2020disentangling} separates PDE-constrained latent dynamics from residual factors in video prediction, and APHYNITY~\cite{yin2021augmenting} augments an incomplete physical model with a minimal neural correction. Neural cellular automata learn local update rules end to end~\cite{mordvintsev2020growing}.
Neural operators learn mappings between functions with kernel integral operators, for example in Fourier space~\cite{li2021fourier,kovachki2023neural}.
These models predict continuous fields such as pixel intensities or temperatures. In our model, a neural operator instead parameterizes the hazard of a discrete event, and observed fire times supervise it.

\begin{figure*}[t]
  \centering
  \includegraphics[width=\linewidth]{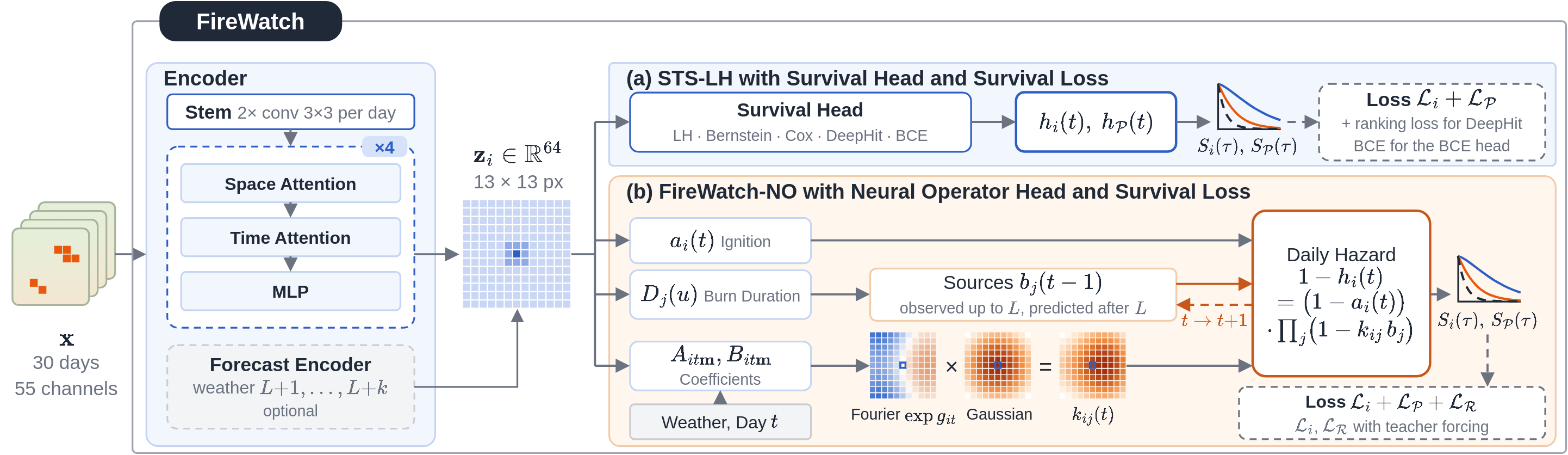}%
  \vspace{0mm}
  \caption{\method{} in two variants on the same encoder architecture, each trained separately.
  (a)~The survival variant \survmodel{} predicts the hazards of every pixel and of the patch from the token $\mathbf z_i$ with a survival head.
  (b)~Our main model \neuralmodel{} adds a neural operator head that combines an ignition hazard with a learned spread kernel coupling neighboring pixels.
  Kernel maps and curves are schematic.}
  \vspace{-2mm}
  \label{fig:arch}
\end{figure*}

\section{Problem Formulation}
\label{sec:overview}
\label{sec:problem}
\label{sec:overview:survival}

A forecast refers to a landmark day $L$ and a patch $\mathcal P$ of $13\times13$ pixels of the datacube.
Its input $\mathbf x$ holds the daily rasters of the 30 days up to $L$ with 55 channels. They comprise active-fire detections~\cite{giglio2016collection}, brightness temperature, surface reflectance, land surface temperature and vegetation, ERA5-Land weather~\cite{munozsabater2021era5land,hersbach2020era5}, indices of the Canadian Fire Weather Index (FWI) System~\cite{vanwagner1987development}, and static layers of land cover, topography, population and infrastructure.
For each pixel $i\in\mathcal P$, the event time $T_i\in\{1,\dots,H\}$ counts the days from $L$ to the first active-fire detection in $i$, up to the maximum horizon $H=100$ days.
A pixel without detection up to day $c_i$, the horizon or the end of the fire season, is right-censored at $c_i$.

Daily detections make $T_i$ discrete. Its distribution follows from the discrete-time hazard $h_i(t)$, the probability of a first detection on day $t$ given that none occurred before, through the survival function
\begin{equation}
  S_i(\tau)=P(T_i>\tau\mid\mathbf x)=\prod_{t=1}^{\tau}\bigl(1-h_i(t)\bigr).
  \label{eq:survival}
\end{equation}
Its complement $F_i(\tau)=1-S_i(\tau)$ is the probability of fire in pixel $i$ within $\tau$ days after $L$.
Any hazards in $(0,1)$ yield a non-increasing curve with $S_i(0)=1$, so a model that predicts hazards provides a valid forecast for any forecast horizon~\cite{gensheimer2019scalable,kvamme2021continuous}.
For the patch, $T_\mathcal{P}=\min_{i\in\mathcal P}T_i$ is the time to the first fire in $\mathcal P$, with survival function $S_\mathcal{P}$.

Training minimizes the negative log-likelihood (NLL) of the observed times. An event on day $T_i$ contributes the probability $S_i(T_i-1)\,h_i(T_i)$, and a pixel censored at $c_i$ contributes $S_i(c_i)$; $\mathcal L_i$ denotes the negative logarithm of this term, and $\mathcal L_\mathcal{P}$ follows in the same way from $S_\mathcal{P}$.
Censored landmarks thus enter training with the information they carry, survival up to $c_i$, rather than as negative labels.
\section{Method}
\label{sec:method}

\method{} comes in two variants with the same spatiotemporal encoder architecture, each trained separately, that predict the hazards of \cref{eq:survival} (\cref{fig:arch}).
The survival variant \survmodel{} (\cref{fig:arch}a, \cref{sec:method:stslh}) maps the token of every pixel with a survival head to its own curve.
Our main model \neuralmodel{} (\cref{fig:arch}b, \cref{sec:method:rd}) replaces this head with a neural operator head, which computes the daily hazard of each pixel from a local ignition term and from the burning pixels around it, weighted by a learned kernel.

\subsection{Encoder and Survival Heads}
\label{sec:method:stslh}
\label{sec:method:backbone}
\label{sec:method:heads}
\noindent\textbf{Encoder.} The encoder (\cref{fig:arch}, left) embeds each of the 30 input days separately with a convolutional stem, which yields one token per pixel and day.
Four transformer blocks then apply divided space--time attention~\cite{bertasius2021spacetime,arnab2021vivit}, with self-attention across the 169 pixels of each day, self-attention across the 30 days of each pixel and a multilayer perceptron (MLP).
Compared with joint attention over all 5{,}070 tokens, this factorization reduces the attended token pairs per block from $25.7$\,M to $1.0$\,M.
For every pixel, the token of day $L$ and the temporal mean of its tokens yield the pixel token $\mathbf z_i\in\mathbb R^{d}$ with $d=64$.
An optional forecast encoder embeds the weather and fire-weather channels of the days $L+1,\dots,L+k$, $k\le30$, and adds a projection of their mean and maximum to $\mathbf z_i$.
The projection starts at zero, so that $k=0$ recovers the model without forecast.
Supp.~A.5 lists all layers and the training schedule.

\noindent
\textbf{Survival Heads.} In \survmodel{}, a survival head maps $\mathbf z_i$ to the hazards $h_i(1),\dots,h_i(H)$ and thus to the survival curve of \cref{eq:survival} (\cref{fig:arch}a).
The heads differ in how they parameterize this curve.
The default logistic-hazard (LH) head predicts one logit per day, and the logistic function turns the $H$ logits into hazards~\cite{gensheimer2019scalable,kvamme2021continuous}.
The Bernstein head models a monotone transformation of the event time with a polynomial in Bernstein form~\cite{campanella2025flexible}, the Cox head predicts one risk score that scales a shared baseline hazard~\cite{katzman2018deepsurv}, and DeepHit predicts the probability of the event on every day directly and adds a ranking loss~\cite{lee2018deephit}.
As a control without survival formulation, a fifth head predicts $F_i(\tau)$ at seven horizons with independent sigmoid outputs and binary cross-entropy (BCE), and unlike the four survival heads, it does not guarantee a non-decreasing curve.
For the patch, a learned query attends over the 169 pixel tokens, and a head of the same type maps the pooled token to the patch hazard $h_\mathcal{P}(t)$ and the curve $S_\mathcal{P}$.
The training loss adds the patch NLL $\mathcal L_\mathcal{P}$ to the pixel NLLs $\mathcal L_i$ of \cref{sec:overview}.

\subsection{Neural Operator Head}
\label{sec:method:rd}
\label{sec:method:training}
\label{sec:method:inference}
\noindent\textbf{From Independent to Coupled Hazards.} In \survmodel{}, every head computes the curve of a pixel from its own token, so the pixels of a patch interact only through their shared input window. A fire that starts after $L$ next to pixel $i$ therefore cannot raise the hazard of $i$, although this is how fire spreads.
\neuralmodel{} keeps the encoder architecture and replaces the survival head by the neural operator head (\cref{fig:arch}b), whose kernel starts from the diffusive part of this mechanism.
Its daily hazard combines a local ignition term with contributions from burning pixels in the $K\times K$ neighborhood $\mathcal N_i$, $K=11$,
\begin{equation}
\small
  1-h_i(t)=\bigl(1-a_i(t)\bigr)\prod_{j\in\mathcal N_i}\bigl(1-k_{ij}(t)\,b_j(t-1)\bigr).
  \label{eq:spread}
\end{equation}
Here $a_i(t)$ is the ignition hazard without neighboring fire, $b_j(t)\in[0,1]$ is the probability that pixel $j$ burns on day $t$, and $k_{ij}(t)$ is the probability that a burning pixel $j$ ignites $i$ within one day.
Every burning neighbor thus makes an independent ignition attempt, as in the cellular automaton of Alexandridis \etal~\cite{alexandridis2008cellular}, and $a_i$ adds a local rate in the manner of endemic--epidemic models~\cite{meyer2017spatiotemporal}.
With $k_{ij}=1-\exp(-\kappa_{ij})$ and binary sources, $-\log\bigl(1-h_i(t)\bigr)=-\log\bigl(1-a_i(t)\bigr)+\sum_{j}\kappa_{ij}(t)\,b_j(t-1)$.
The sum over $j$ is a kernel integral operator applied to the field of burning pixels, the building block of a neural operator~\cite{li2021fourier,kovachki2023neural}.
Three heads on $\mathbf z_i$ supply the terms of \cref{eq:spread}, one per row of \cref{fig:arch}b, namely the ignition hazard, the burn duration and the coefficients of the kernel.

\noindent\textbf{Ignition and Sources.} The ignition head predicts the logits of $a_i(t)$ for the $H$ days.
The burn-duration head predicts $D_j(u)$, the probability that a fire ignited $u$ days earlier is still active.
Sources are the detections observed up to $L$ in a $23\times23$ window around $\mathcal P$ and, after $L$, the predicted fires.
$D_j$ weights each source by its age and yields $b_j(t-1)$.
A pixel that ignites on day $t$ therefore becomes a source on day $t+1$, and the process runs forward over $t=1,\dots,H$.

\noindent\textbf{Weather-Conditioned Kernel.} The kernel operator decides which neighbors a burning pixel ignites and thus where new fire appears, so it drives the maps of new fire, in which \neuralmodel{} gains most over \survmodel{} (\cref{sec:results:firemap}). For the offset $\mathbf d_{ij}$ from $j$ to $i$ in kilometers, the kernel intensity is
\begin{equation}
  \kappa_{ij}(t)=\exp\Bigl(b_0-\frac{\lVert\mathbf d_{ij}\rVert^2}{2s^2}+g_{it}(\mathbf d_{ij})\Bigr),
  \label{eq:kernel}
\end{equation}
where the isotropic Gaussian with global strength $b_0$ and width $s$ is the Green's function of diffusion and
\begin{equation}
\small
  g_{it}(\mathbf d)=\sum_{\mathbf m\in\mathcal M}\Bigl[A_{it\mathbf m}\cos\frac{2\pi\,\mathbf m^{\top}\mathbf d}{\ell}+B_{it\mathbf m}\sin\frac{2\pi\,\mathbf m^{\top}\mathbf d}{\ell}\Bigr]
  \label{eq:fourier}
\end{equation}
is a truncated Fourier series in physical frequency, as in the kernel of a Fourier neural operator layer~\cite{li2021fourier}.
The set $\mathcal M$ holds the integer modes $\mathbf m$ with $|m_x|,|m_y|\le4$ of one half-plane, and the period is $\ell=80$\,km, so the shortest wavelength is 20\,km.
The kernel head, a two-layer network, predicts the coefficients $A_{it\mathbf m}$ and $B_{it\mathbf m}$ for every receiver $i$ and day $t$ from the weather of that day (wind vector, wind speed, Initial Spread Index (ISI) and Buildup Index (BUI)), the fuel type and a projection of $\mathbf z_i$, so the correction $g_{it}$ can elongate the kernel along the wind or shift it downwind.
The output layer starts at zero, so training begins from the isotropic kernel.
The neural operator head is therefore a learned kernel integral operator in physical coordinates~\cite{li2021fourier,kovachki2023neural}, whereas the encoder works on the fixed 5\,km grid of the datacube, on which we train and test the model.
Two additional linear terms in the weather channels of day $t$ shift the logits of $a_i(t)$ and $k_{ij}(t)$.
Without a forecast, the weather of day $L$ conditions all days, and with a forecast, each day uses its own.

\noindent\textbf{Training and Inference.} Given the sources of the previous day, the events of different pixels on one day are independent.
The patch curve $S_\mathcal{P}(\tau)=\prod_{t\le\tau}\prod_{i\in\mathcal P}\bigl(1-\tilde h_i(t)\bigr)$ uses hazards $\tilde h_i$ that count only the sources observed up to $L$, with their burn duration, and yields $\mathcal L_\mathcal{P}$.
No pixel of $\mathcal P$ burns after $L$ before the first fire in the patch, so this curve misses only new fires outside $\mathcal P$ before $T_\mathcal{P}$.
For the pixel likelihoods $\mathcal L_i$, teacher forcing inserts the observed first-fire times of all pixels in the window as sources, so $\mathcal L_i$ conditions on the observed fire history instead of integrating over future sources.
A third term $\mathcal L_\mathcal{R}$ evaluates the same process with teacher forcing on regions around training fires, which contain more of a fire front than one patch.
The training loss is the unweighted sum $\mathcal L_\mathcal{P}+\mathcal L_i+\mathcal L_\mathcal{R}$.
At test time, a mean-field rollout replaces each future source with its expected value, approximating the survival curves $S_i(\tau)$ for all pixels.
Under the FireMPC protocol, the patch score is $1-S_\mathcal{P}(\Delta t+1)$ with hazards $\tilde h_i$, where the kernel for each forecast day weights sources observed up to $L$, and the rollout yields the pixel maps.

\section{Experimental Setup}
\label{sec:setup}
\textbf{Data and Splits.} The \datasetPrev{} datacube~\cite{mpcfire2025} holds daily rasters on a $0.045^\circ$ grid (about 5\,km) over Canada for 2000--2025, of which we use the fire seasons (Apr.--Sep.), with the 55 input channels of \cref{sec:problem} (\cref{fig:inputs}, top).
All main experiments use the temporal split with training on 2000--2019, validation on 2020--2022, and testing on 2023--2025; the test period includes the record season 2023 and shares no input window with training.
A block split and a random split reassign the datacube landmarks and the \datasetPrev{} samples, and we measure sensitivity to the choice of split (Supp.~A.2).
On every split, \survmodel{} and \neuralmodel{} train on the datacube landmarks in the training part, and our U-Net trains on the \datasetPrev{} samples of this part, on the temporal split the 4{,}347 released training samples. On the temporal split, the variants \survmodel{}$^\ast$ and \neuralmodel{}$^\ast$ train only on these samples.
As a second region, we build \dataset{}, a datacube for Europe with 55 channels and the \datasetPrev{} encoding for 2005--2026, split by years like the temporal split (\cref{fig:inputs}, bottom, Supp.~A.3). \\ 
\textbf{Evaluation Protocol.} We label each released \datasetPrev{} test sample by fire in its $13\times13$ patch on a target day $D$, the day after its last stored day (Supp.~A.4), and feed the 30 input days that end $\Delta t+1$ days before $D$, for the horizons $\Delta t\in\{1,7,15,30\}$ of the benchmark.
Our models answer all four offsets with one model and score the patch with $F_\mathcal{P}(\Delta t+1)$ at the landmark $L=D-\Delta t-1$.
Because the samples hold one positive per two negatives, we also evaluate the full survival curves on 100{,}000 random landmarks of the test years, with the first fire in the patch within $H=100$ days as the event. \\
\textbf{Weather Forecast.} Models with forecast input train with the ERA5-Land weather of up to 30 days after the landmark, and receive at test time the GEFSv12 forecast~\cite{zhou2022gefsv12} issued after day $L$, mapped to the units of the datacube, and never reanalysis weather (Supp.~A.4).
Our GEFSv12 data cover 2021--2025, so test days before 2021 on the block and random split keep the weather of day $L$. \\
\textbf{Baselines.} We compare with the 13 networks reported for FireMPC~\cite{mpcfire2025} and with our reimplementation of its 3D U-Net~\cite{cicek2016unet}, which trains one network per $\Delta t$ on the \datasetPrev{} samples.
Persistence scores a patch by its number of fire pixels per day, averaged over the 30 input days, and needs no training. Climatology is a logistic regression on the location's historical fire frequency and day of year, fitted on the \datasetPrev{} training samples. Both yield only a ranking, so we report their PR-AUC alone.
For the fire maps, a distance buffer scores a cell higher the closer it lies to the fire of the
last three input days.
Further baselines comprise the FWI System, logistic regression and gradient boosting, six survival and occurrence models from the fire and survival-analysis literature~\cite{nadeem2020mesoscale,preisler2004probability,woolford2021ontario,morin2015survival,tremblay2018survival,vock2016adapting,wids2026,barnwal2022survival}, a linear spread model~\cite{meyer2017spatiotemporal} and a Hawkes model~\cite{xu2023spatiotemporal}, the cellular automata PyTorchFire~\cite{xia2025pytorchfire} and the neural-parameterized automaton~\cite{zhenirovskyy2026neural}, and a standalone Fourier neural operator~\cite{li2021fourier}.
Supp.~A.6 defines all baselines and their training data. \\
\textbf{Metrics.} Following FireMPC~\cite{mpcfire2025}, we report PR-AUC~\cite{saito2015precision}, which depends only on the ranking of the scores. For F1 at a threshold of 0.5, expected calibration error (ECE, 10 bins) and the Brier score, isotonic regression~\cite{zadrozny2002transforming} on the \datasetPrev{} validation samples maps the scores to probabilities per model, $\Delta t$ and seed.
On the random landmarks, we report the time-dependent concordance C$^{td}$~\cite{antolini2005time} and the integrated Brier score (IBS)~\cite{graf1999assessment} after a monotone recalibration on validation landmarks (Supp.~A.4).
Unless stated otherwise, all values are means over three seeds. \\
\textbf{Implementation Details.} \survmodel{} and \neuralmodel{} train from scratch on 240{,}000 landmarks of the training years, half random and half before observed fire, with AdamW~\cite{loshchilov2019decoupled} for 30{,}000 steps at batch size 32 and learning rate $3\cdot10^{-4}$. We evaluate the exponential moving average of the final weights without selecting a model (Supp.~A.5).

\section{Results}
\label{sec:results}
\begin{table}[t]
  \centering
  \footnotesize
  \setlength{\tabcolsep}{3.2pt}
  \scalebox{1.03}{
  \begin{tabular}{@{}l ccccc c@{}}
    \toprule
    & \multicolumn{5}{c}{PR-AUC$\uparrow$ at $\Delta t$} & F1$\uparrow$ \\
    \cmidrule(lr){2-6} \cmidrule(lr){7-7}
    Model & 1 & 7 & 15 & 30 & Mean & $\Delta t=1$ \\
    \midrule
    \multicolumn{7}{@{}l}{\emph{Reported in~\cite{mpcfire2025}}} \\
    3D U-Net$^\dagger$       & .678 & -- & -- & -- & -- & .714 \\
    TSMixer$^\dagger$        & .673 & -- & -- & -- & -- & .713 \\
    MambaHSI$^\dagger$       & .651 & -- & -- & -- & -- & .729 \\
    \midrule
    \multicolumn{7}{@{}l}{\emph{Trained on the \datasetPrev{} samples}} \\
    3D U-Net (ours)          & .669 & .589 & .554 & .489 & .575 & .715 \\
    \survmodel{}$^\ast$      & .764 & .684 & .621 & .539 & .652 & .810 \\
    \neuralmodel{}$^\ast$    & .775 & \textbf{.700} & \textbf{.625} & .533 & .658 & .813 \\
    \midrule
    \multicolumn{7}{@{}l}{\emph{Reference scores}} \\
    Persistence              & .734 & .614 & .496 & .373 & .554 & -- \\
    Climatology              & .350 & .350 & .350 & .350 & .350 & -- \\
    \midrule
    \multicolumn{7}{@{}l}{\emph{\datasetPrev{} trained on landmarks of the datacube}} \\
    FWI                      & .550 & .410 & .389 & .334 & .421 & .507 \\
    Gradient boosting        & .734 & .676 & .593 & .509 & .628 & .801 \\
    IPCW boosting            & .730 & .667 & .597 & .508 & .626 & .799 \\
    PyTorchFire              & .688 & .465 & .374 & .322 & .462 & .782 \\
    Neural-param.\ CA        & .687 & .461 & .369 & .317 & .459 & .783 \\
    \survmodel{}             & \textbf{.778} & .680 & .611 & \textbf{.543} & .653 & .813 \\
    \neuralmodel{}           & .776 & .698 & .621 & .540 & \textbf{.659} & \textbf{.816} \\
    \midrule
    \multicolumn{7}{@{}l}{\emph{\dataset{}, trained on landmarks of the datacube}} \\
    FWI                      & .369 & .337 & .344 & .274 & .331 & .000 \\
    Gradient boosting        & .559 & .408 & .354 & .325 & .412 & .306 \\
    IPCW boosting            & .523 & .381 & .257 & .253 & .354 & .078 \\
    PyTorchFire$^\ddagger$   & .592 & .324 & .180 & .145 & .310 & .589 \\
    Neural-param.\ CA$^\ddagger$ & .594 & .293 & .159 & .139 & .296 & .607 \\
    \survmodel{}             & .684 & .445 & .361 & .312 & .451 & .522 \\
    \neuralmodel{}           & \textbf{.724} & \textbf{.465} & \textbf{.391} & \textbf{.363} & \textbf{.486} & \textbf{.649} \\
    \bottomrule
  \end{tabular}
  }
  \caption{\textbf{Results for \datasetPrev{} and \dataset{}:} Temporal split, 15{,}000 test samples of 2023--2025.
  Mean over $\Delta t\in\{1,7,15,30\}$, $^\dagger$reported at $\Delta t=1$ only.
  On \dataset{}, we draw the test samples in the FireMPC style, $^\ddagger$the automata keep their parameters from \datasetPrev{}, and Supp.~A.8 lists all models. Bold: best value per column and dataset among the rows shown.}
  \label{tab:firempc}
  \vspace{-4mm}
\end{table}
\textbf{FireMPC Benchmark.}
\label{sec:results:firempc}
\Cref{tab:firempc} compares our models with the 13 networks that FireMPC~\cite{mpcfire2025} reports at $\Delta t=1$.
Our reimplemented 3D U-Net trains one network per $\Delta t$ and reaches 0.669 at $\Delta t=1$, 0.009 below the reported value, whereas one \survmodel{} and one \neuralmodel{} without weather after the landmark serve all four $\Delta t$.
\survmodel{} reaches 0.778, 0.680, 0.611 and 0.543 with a range over seeds of at most 0.014 (Supp.~A.10), and \neuralmodel{} reaches 0.776, 0.698, 0.621 and 0.540.
Both exceed all reported networks at $\Delta t=1$ (best 0.678) and the U-Net at every $\Delta t$, with means of 0.653 and 0.659 against 0.575 for the U-Net.
Trained only on the \datasetPrev{} samples, \survmodel{}$^\ast$ and \neuralmodel{}$^\ast$ also exceed every reported network at $\Delta t=1$ and the U-Net at every $\Delta t$, with the checkpoint selected by the mean validation PR-AUC. %
The Brier score of \neuralmodel{} lies below that of every baseline in \cref{tab:firempc} at every $\Delta t$ (Supp.~A.8).
In our reproduction of the FireMPC protocol, the label is fire on the target day, whereas our models predict fire on any day up to it. On this cumulative event, with the U-Net retrained on it, \survmodel{} leads by 0.111 to 0.129 at every $\Delta t$ and \neuralmodel{}, with one seed, by 0.104 to 0.132 (Supp.~A.8).

Persistence already reaches 0.734 at $\Delta t=1$, so the fire history in the input explains most of the score at short horizons, and the margin of \survmodel{} over persistence grows from 0.044 at $\Delta t=1$ to 0.170 at $\Delta t=30$. Gradient boosting also matches persistence at $\Delta t=1$ (0.734), and the two cellular automata fall below the FWI at $\Delta t=30$ because they cannot ignite a cell away from burning cells.
Of the additional models (Supp.~A.8), the linear spread model and the Hawkes model exceed \survmodel{} at $\Delta t=7$ (0.694 and 0.687 against 0.680), but not \neuralmodel{} (0.698).
On \dataset{}, \neuralmodel{} exceeds every other model trained on landmarks by 0.020 to 0.040 at every $\Delta t$, whereas \survmodel{} falls below gradient boosting at $\Delta t=30$ (0.312 against 0.325).
The survival formulation alone does not raise the PR-AUC, because sigmoid outputs at seven horizons on the same encoder stay within 0.007 of \survmodel{}, but 20.8\,\% of their curves decrease between horizons (Supp.~A.5). With censoring at 30 days, the curves we interpolate from the four U-Net networks reach a C$^{td}$ of 0.825 and an IBS of 0.0291 on the random test landmarks, compared with 0.906 and 0.0231 for \survmodel{}, so the survival formulation improves the curves rather than the PR-AUC.

\noindent\textbf{Neural Operators.}
\label{sec:results:no}
\Cref{tab:no} compares \neuralmodel{} with a standalone Fourier neural operator (FNO)~\cite{li2021fourier} that replaces encoder and head of \survmodel{} (Supp.~A.6). Without weather, both operator models with the survival likelihood exceed the U-Net at every $\Delta t$ and lead \survmodel{} at $\Delta t=7$ and 15 by up to 0.018 for \neuralmodel{}, while they lie within 0.015 of \survmodel{} at $\Delta t=1$ and 30, and their C$^{td}$ and IBS stay within 0.003 and 0.0006. 
With binary cross-entropy, the FNO stays within 0.006 of the survival FNO, but its center-pixel curve decreases on at least one of the 100 days for 99\,\% of the test landmarks. Trained only on the \datasetPrev{} samples, \neuralmodel{}$^\ast$ exceeds \survmodel{}$^\ast$ at $\Delta t\le15$ by 0.004 to 0.016 (\cref{tab:firempc}).
Kernel variants with a free kernel, a learned kernel in km, or a reaction--diffusion kernel with and without a learned correction lie within 0.010 of the Fourier kernel at $\Delta t=1$ and 30 on the temporal split (Supp.~A.13).

\begin{table}[t]
  \centering
  \footnotesize
  \setlength{\tabcolsep}{3.4pt}
  \scalebox{1.0}{
  \begin{tabular}{@{}lcccccc@{}}
    \toprule
    & \multicolumn{4}{c}{PR-AUC$\uparrow$ at $\Delta t$} & & \\
    \cmidrule(lr){2-5}
    Model & 1 & 7 & 15 & 30 & C$^{td}\uparrow$ & IBS$\downarrow$ \\
    \midrule
    \multicolumn{7}{@{}l}{\emph{No weather after the landmark}} \\
    3D U-Net (ours)                 & .669 & .589 & .554 & .489 & -- & -- \\
    \survmodel{}                    & .778 & .680 & .611 & .543 & .891 & .0458 \\
    FNO, cross-entropy              & .760 & .697 & .625 & .551 & .894 & .0448 \\
    FNO, survival                   & .763 & .692 & .622 & .545 & .893 & .0452 \\
    \neuralmodel{}                  & .776 & .698 & .621 & .540 & .894 & .0453 \\
    \midrule
    \multicolumn{7}{@{}l}{\emph{GEFSv12 forecast}} \\
    \survmodel{}                    & .786 & .690 & .617 & .547 & .889 & .0449 \\
    FNO, survival                   & .780 & .706 & .628 & .552 & .891 & .0446 \\
    \neuralmodel{}                  & .807 & .699 & .619 & .545 & .894 & .0449 \\
    \bottomrule
  \end{tabular}
  }
  \caption{\textbf{Neural Operators with Survival Loss and Weather Forecast} (temporal split): means over three seeds.
  FNO: standalone Fourier neural operator~\cite{li2021fourier}, trained with binary cross-entropy or with the survival likelihood.
  GEFSv12: trained with up to 30 days of weather after the landmark and evaluated with the GEFSv12 forecast issued at 0 UTC on the day after the landmark.  C$^{td}$, IBS: patch curves on random test landmarks of 2023--2025 after recalibration on validation landmarks. --: not evaluated.}
  \label{tab:no}
\end{table}

\begin{table}[t]
  \centering
  \footnotesize
  \setlength{\tabcolsep}{2.4pt}
  \scalebox{1.0}{
  \begin{tabular}{@{}l cc cc cc cc@{}}
    \toprule
    & \multicolumn{2}{c}{Temporal} & \multicolumn{2}{c}{Block} & \multicolumn{2}{c}{Random} & \multicolumn{2}{c}{Europe} \\
    \cmidrule(lr){2-3} \cmidrule(lr){4-5} \cmidrule(lr){6-7} \cmidrule(lr){8-9}
    Model & 1 & 30 & 1 & 30 & 1 & 30 & 1 & 30 \\
    \midrule
    Climatology        & .350 & .350 & .521 & .521 & .421 & .421 & .440 & .440 \\
    3D U-Net (ours)    & .669 & .489 & .779 & .654 & .749 & .698 & .589 & .537 \\
    \survmodel{}       & .778 & .543 & .792 & .631 & .774 & .604 & .684 & .312 \\
    \neuralmodel{}     & .776 & .540 & .799 & .622 & .766 & .591 & .724 & .363 \\
    \bottomrule
  \end{tabular}
  }
  \caption{\textbf{Data Splits:} PR-AUC$\uparrow$ at $\Delta t=1$ and 30 on three splits of the Canadian datacube and on \dataset{}, no weather after the landmark, means over three seeds. Values are comparable only within a split.}
  \vspace{-4mm}
  \label{tab:main}
\end{table}

\noindent\textbf{Weather Forecast.}
\label{sec:results:weather}
In \cref{tab:no}, the forecast raises the PR-AUC at $\Delta t=1$ by 0.008 for \survmodel{}, 0.017 for the FNO and 0.031 for \neuralmodel{}, and changes it by $-0.002$ to $+0.014$ at $\Delta t\ge7$. With the forecast, \neuralmodel{} exceeds \survmodel{} by 0.021 at $\Delta t=1$ and 0.009 at $\Delta t=7$, whereas the FNO leads \neuralmodel{} at $\Delta t\geq7$ by 0.007 to 0.009.

\noindent\textbf{Splits and Europe.}
\label{sec:results:splits}
\Cref{tab:main} repeats the U-Net, \survmodel{} and \neuralmodel{} on the block and random split and on \dataset{} (Supp.~A.12).
On the three Canadian splits, \survmodel{} and \neuralmodel{} exceed the climatology and the persistence at every $\Delta t$.
They also exceed the U-Net at every $\Delta t$ on the temporal split, whereas the U-Net is ahead at $\Delta t=30$ on the block split and at $\Delta t\geq7$ on the random split, where 78\,\% of the test
samples share input pixel-days with a training sample (Supp.~A.2).
On \dataset{}, \survmodel{} and \neuralmodel{} exceed the U-Net at $\Delta t=1$ (0.684 and 0.724 against 0.589). From $\Delta t=7$ on, the U-Net leads both models, and from $\Delta t=15$ on, the climatology leads as well.
At $\Delta t=30$, \survmodel{} and \neuralmodel{} reach 0.312 and 0.363, against 0.537 for the U-Net and 0.440 for the climatology. On the cumulative event of \cref{sec:results:firempc}, with the U-Net retrained on it, \survmodel{} and \neuralmodel{} lead the U-Net on \dataset{} by 0.069 to 0.110 and 0.068 to 0.111 at every $\Delta t$, and only 38\,\% of the European positive test samples still burn on the target day, against 70\,\% in Canada (Supp.~A.8, A.9).
With the GEFSv12 forecast, \neuralmodel{} exceeds \survmodel{} at $\Delta t=1$ on all three Canadian splits (Supp.~A.11).

\begin{figure}[t]
  \centering
  \includegraphics[width=\linewidth]{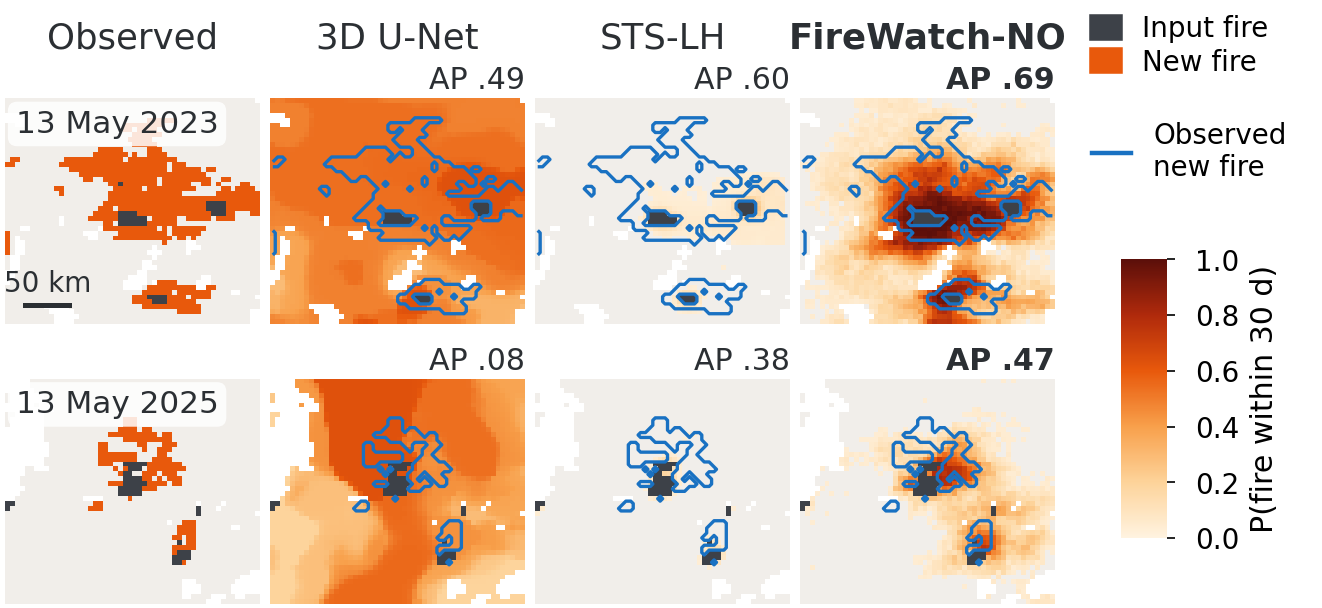}
  \vspace{-5mm}
  \caption{New fire within 30 days for two of the 60 test fire complexes, chosen where \neuralmodel{} follows the observed spread well (means over all 60 in \cref{sec:results:firemap}). Dark gray: fire in the 30-day input window. Orange and blue contours on the maps: observed new fire up to day $L+30$. Maps: patch probability per cell for the 3D U-Net (three seeds), cell probability for \survmodel{}, and share of Monte Carlo paths without weather after the landmark for \neuralmodel{} (one seed).
  AP: average precision for new fire within 30 days.}
  \vspace{-2mm}
  \label{fig:firemap}
\end{figure}

\noindent\textbf{Fire Maps.}
\label{sec:results:firemap}
We turn the pixel curves into maps of new fire for the 60 test fire complexes with the largest growth after the landmark and score every cell outside the input fire by its probability of burning within 7 and 30 days (\cref{fig:firemap}).
\neuralmodel{} simulates the coupled hazards with Monte Carlo paths, and \survmodel{} scores each cell from the patch centered on it.
With the GEFSv12 forecast, \neuralmodel{} reaches the highest average precision of new fire cells (0.324 and 0.349, against 0.241 and 0.314 for the distance buffer and 0.288 and 0.317 for \survmodel{}) and estimates the new burned area more closely than the buffer (mean absolute log ratio 0.72 and 0.67 against 0.87 and 1.21). \survmodel{} underestimates this area, while the U-Net overestimates it.
The coupling raises the patch PR-AUC of \survmodel{} at $\Delta t=7$ and 15 by 0.018 and 0.010, more than the spread over seeds (Supp.~A.10), and it sets the spatial extent of the forecast. Without weather, \neuralmodel{} misestimates the new burned area by a mean absolute log ratio of 0.85 and 0.53, against 3.83 and 5.33 for \survmodel{} and 3.21 and 1.96 for the FNO (Supp.~A.14).

\begin{figure}[t]
  \centering
  \includegraphics[width=\linewidth]{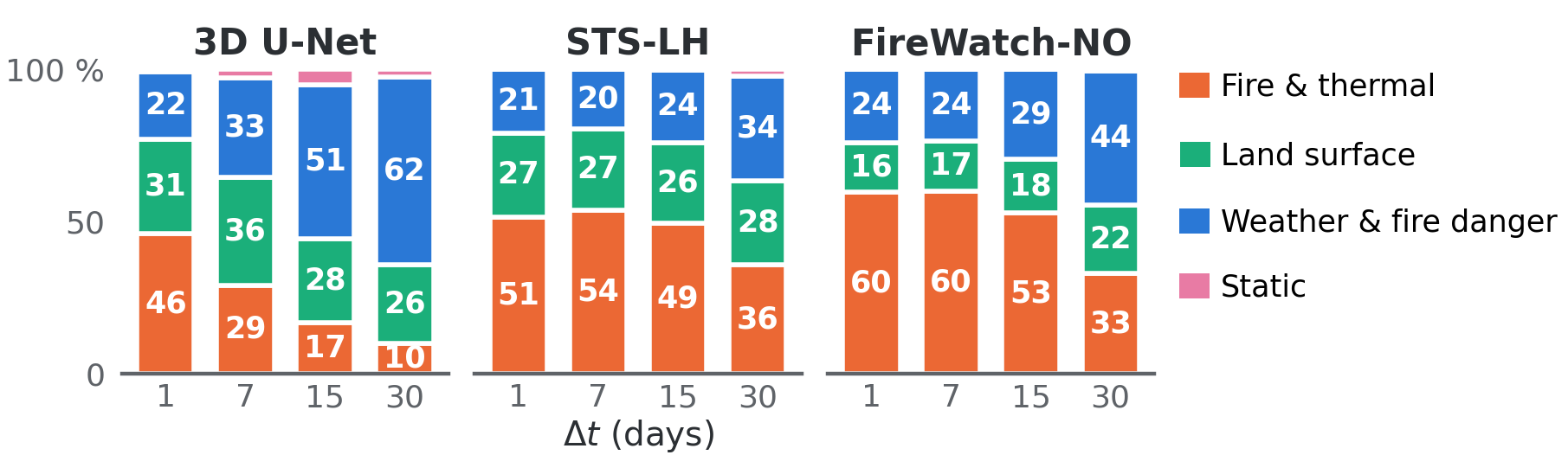}
  \vspace{-7mm}
  \caption{Share of each input group in the Shapley values of the patch PR-AUC in percent, temporal split.}
  \label{fig:shapley}
  \vspace{-4mm}
\end{figure}

\noindent\textbf{Input Importance.}
\label{sec:results:shap}
We train one network per model with random dropout of ten input groups and without weather after the landmark, and compute exact Shapley values of the PR-AUC over all 1{,}024 subsets on up to 6{,}000 test samples.
\Cref{fig:shapley} sums them into four groups and shows the share of each group, namely fire and thermal (fire history and brightness temperature), land surface (vegetation, land surface temperature and reflectance), weather and fire danger (ERA5-Land weather and fire-danger indices), and static inputs (infrastructure, terrain and land cover).
From $\Delta t=1$ to $\Delta t=30$, the share of the fire history and the brightness temperature falls for all three models on all three splits (Supp.~A.15), and the share of the weather and the fire-danger indices rises (\neuralmodel{} on the temporal split from 60\,\% to 33\,\% and from 24\,\% to 44\,\%).

\section{Discussion and Limitations}
\label{sec:limitations}

A cell of about 5\,km counts as burning on a day when MODIS detects fire anywhere in it, so the data record when a cell first burns, but not the position, rate of spread, or intensity of the fire front. Our forecasts can thus guide where fire-fighting resources are positioned across a region over the coming days and weeks, but not how crews attack a fire, which requires spread simulators at meter resolution~\cite{finney1998farsite,tymstra2010prometheus}.
The event is the first MODIS detection of fire in a cell, which can occur later than the actual ignition while a fire is still small. Each curve also ends at this first detection, although 12.7\,\% of the fire days after a fire-free week fall on a cell that burned within the preceding 100 days, so our models do not predict renewed fire activity.
In our reproduction of the FireMPC protocol, the label is fire in the patch on the target day, whereas our models score the first fire up to the target day (\cref{sec:results:firempc}).
On \dataset{}, \survmodel{} and \neuralmodel{} see no patch location and fall below the climatology from 15 days on, although both lead a U-Net retrained on the cumulative event (Supp.~A.8).


\section{Conclusion}
\label{sec:conclusion}
We introduced a novel approach for modeling wildfires as a dense, discrete-time survival prediction task on Earth observation datacubes. %
Under the FireMPC protocol, both of our \method{} variants exceeded every reported network at one day and our reimplemented 3D U-Net at every horizon, even when trained only on the \datasetPrev{} samples.
The neural operator head of \neuralmodel{}, which couples the hazards of neighboring pixels through a weather-conditioned Fourier kernel, raised the PR-AUC at 7 and 15 days without weather and at one day with the GEFSv12 forecast, and it improved the estimated area of new fire, whereas the shape of new fire on the 5\,km grid stayed close to that of a distance baseline (Supp.~A.14).
Future work could incorporate local fire climatology as a baseline hazard for first satellite detection and extend the survival model to predict how long fire activity persists and when it recurs.

\section*{Acknowledgments}
This work is supported by ERC grant \#101170158 - WildfireTwins.
This research was conducted using the infrastructure of the Pozna{\'n} Supercomputing and Networking Center (PSNC).
We used Claude (Anthropic) to assist with revising text, code, analyses, and figures, and with checking references. The authors reviewed all content and take full responsibility for it.

{
    \small
    \bibliographystyle{ieeenat_fullname}
    \bibliography{refs}
}

\clearpage
\maketitlesupplementary
\appendix
\renewcommand{\topfraction}{0.9}\renewcommand{\dbltopfraction}{0.9}\renewcommand{\bottomfraction}{0.5}
\renewcommand{\textfraction}{0.07}\renewcommand{\floatpagefraction}{0.8}\renewcommand{\dblfloatpagefraction}{0.8}
\setcounter{topnumber}{3}\setcounter{dbltopnumber}{3}\setcounter{bottomnumber}{2}\setcounter{totalnumber}{5}
\makeatletter\setlength{\@fptop}{0pt}\setlength{\@dblfptop}{0pt}\makeatother
\makeatletter\setlength{\@fpsep}{12pt}\setlength{\@dblfpsep}{12pt}\setlength{\@fpbot}{0pt plus 1fil}\setlength{\@dblfpbot}{0pt plus 1fil}\makeatother
\widowpenalty=10000 \clubpenalty=10000 \displaywidowpenalty=10000
\makeatletter
\setlength{\parskip}{0pt}
\@clubpenalty=10000 %
\setlength{\abovedisplayskip}{10pt}\setlength{\abovedisplayshortskip}{10pt}\setlength{\belowdisplayskip}{13.4pt}\setlength{\belowdisplayshortskip}{13.4pt}
\setlength{\floatsep}{12pt}\setlength{\dblfloatsep}{12pt}
\setlength{\textfloatsep}{12pt}\setlength{\dbltextfloatsep}{12pt}
\def\cvprsubsection{\@startsection{subsection}{2}{\z@}{-\dimexpr12pt-1sp\relax}{1sp}{\elvbf}}%
\renewcommand\paragraph{\@startsection{paragraph}{4}{\z@}{12pt}{-1em}{\normalfont\normalsize\bfseries}}
\newcount\fw@n
\def\fw@gridbox{\fw@n=\numexpr\ht\@currbox+\dp\@currbox\relax
  \divide\fw@n 786432 \multiply\fw@n 786432
  \ifnum\fw@n<\numexpr\ht\@currbox+\dp\@currbox\relax \advance\fw@n 786432 \fi
  \global\setbox\@currbox\vbox to \fw@n sp{\vfil\unvbox\@currbox\kern\z@}}
\apptocmd{\@endfloatbox}{\fw@gridbox}{}{\PackageWarning{supp}{grid patch failed}}
\raggedbottom
\emergencystretch=1em %
\makeatother

\section{Supplementary Material}
\vspace{5.02pt}%
\label{supp:main}

\subsection{Input Channels in Canada and Europe}
\label{supp:inputs}
\Cref*{fig:inputs} of the main paper shows seven of the 55 input channels on 20 August 2023 and the active-fire detections of the 2023 season for both datacubes.
The Canadian datacube covers $928\times1968$ cells and the fire seasons (1 April--30 September) of 2000--2025, and \dataset{} covers Europe with $835\times1025$ cells and the seasons 1 April--4 November of 2005--2026.
Both use the $0.045^\circ$ grid and the same 55 channels, 42 daily and 13 static.

\subsection{Data Splits}
\label{supp:splits}
\Cref{tab:supp_split_def} defines the three splits.
Each split divides two sets of samples into training, validation and test.
The first set, the 26{,}112 \datasetPrev{} samples, defines the FireMPC protocol and trains the U-Net. The second set, the landmarks of the datacube, trains all other models and defines the random-landmark evaluation.
The released \datasetPrev{} dataset assigns every sample to training, validation or test by its year, and the temporal split keeps this assignment.
The block split divides the datacube into blocks of one calendar year and a tile of $64\times64$ pixels (about 320\,km). Each block goes as a whole into one part, so that samples close in space and time do not end up in different parts. For the same reason, the split keeps each fire event in one block and removes 1{,}534 training and validation samples within 12 pixels and 90 days of a sample of another part.
Its training and test samples share no input window, but 12\,\% of the test positives have a training positive within 25 pixels and 14 days.
The random split assigns every landmark by a fixed hash of its day and position (70/10/20\,\%) without a buffer, as is common in the literature, and it assigns the \datasetPrev{} samples randomly in the proportions 70/10/20, stratified by label and year.
Leakage counts the test samples whose stored window of $13\times13$ pixels and 61 days shares pixel-days with a training sample.
On the random split, 78\,\% of the \datasetPrev{} test samples share input pixel-days with a training sample, 79\,\% of the training landmarks overlap a test landmark in space and time, and 67 of the 71 large events span more than one part.
Its scores therefore do not measure generalization to unseen fires.
On every split, all models train from scratch with the protocol of \cref*{sec:setup} of the main paper and calibrate on its validation samples. \Cref{supp:results:weather,supp:results:main,supp:results:arch} cover all splits.

\begin{table*}[t]
  \centering
  \footnotesize
  \setlength{\tabcolsep}{3.5pt}
  \begin{tabular}{@{}llllcccc@{}}
    \toprule
    Split & Unit & Validation & Test & \datasetPrev{} samples & Pos.\ rate & Leakage & Large events \\
    & & & & train / val / test & test & test & train / val / test \\
    \midrule
    Temporal & year & 2020--2022 & 2023--2025 & 4{,}347 / 6{,}765 / 15{,}000 & .234 & 0\,\% & 34 / 2 / 35 \\
    Block & year $\times$ $64^2$ px & all years & all years & 16{,}873 / 2{,}483 / 5{,}222 & .249 & 0\,\% (12.1\,\%) & 49 / 7 / 15 \\
    Random & landmark & all years & all years & 18{,}279 / 2{,}611 / 5{,}222 & .225 & 78.0\,\% (89.9\,\%) & 68 / 1 / 2 \\
    \bottomrule
  \end{tabular}
  \caption{Definition of the three splits.
  \datasetPrev{} samples: $13\times13$ patches of the benchmark, selected with one positive per two negatives (\cref{supp:results:selection}).
  Pos.\ rate: share of test samples with fire in the patch on the target day.
  Leakage: share of test samples whose stored window shares pixel-days with a training sample, in parentheses the share of test positives with a training positive within 25 pixels and 14 days.
  Large events: fire events with at least 300 fire pixel-days, assigned to the part that holds most of their samples.
  Landmarks of the datacube: 240{,}000 for training (half random, half placed 1--100 days before a fire), 100{,}000 random test landmarks and 50{,}000 random validation landmarks on every split.}
  \label{tab:supp_split_def}
\end{table*}

\subsection{Construction of \dataset{}}
\label{supp:dataset}

For Europe, we build \dataset{} with the structure of the \datasetPrev{} datacube~\cite{mpcfire2025}, so that the landmarks, the event times of \cref*{eq:survival} and the models of \cref*{sec:method} of the main paper apply without change.
It has the same 55 channels, the same 8-bit encoding with a fixed range per channel and the same pixel size. The paragraphs below give the data sources and the processing steps.

\paragraph{Area, Grid and Period.}
The grid has \datasetPrev{}'s pixel size of $0.045^\circ$ (about 5\,km) and spans $11^\circ$\,W--$35^\circ$\,E and $34^\circ$\,N--$71.5^\circ$\,N in $835\times1025$ pixels.
The forecast area holds the land pixels (MCD12Q1 classes other than water~\cite{friedl2022mcd12q1}) of the countries that the Large Scale International Boundaries of the US Department of State (LSIB, 2017) assign to Europe, west of $34.7^\circ$\,E. It excludes the last seven grid columns and holds 403{,}209 pixels.
The \datasetPrev{} datacube is mosaicked from download tiles with an offset per tile~\cite{firempc2026code}, whereas \dataset{} uses a single grid without offsets.
Each season runs from April~1 to November~4, and the season of 2026 ends on October~31, the last day of MOD14A1 available when we built it.
The 22 seasons of 2005--2026 hold 4{,}792 days.
\datasetPrev{} holds whole years~\cite{mpcfire2025}, and the FireMPC code samples May to October~\cite{firempc2026code}, whereas our Canadian datacube (\cref*{sec:setup} of the main paper) holds April to September.

\paragraph{Daily Channels.}
\Cref{tab:supp_dataset_channels} lists the 42 daily channels.
We download the same source data as FireMPC~\cite{mpcfire2025} through Google Earth Engine~\cite{gorelick2017gee} and compute the daily channels from them.
For the fire channel of 17 days, we read NASA's archive instead (below).
FireMPC's public preprocessing code~\cite{firempc2026code} serves as the reference, including its 8-bit encoding with a fixed range per channel. Where the code leaves a choice open, we take the setting that reproduces the released Canadian rasters best.

As in the released rasters, the fire channel uses Terra only, and a pixel holds a fire if any of its $5\times5$ MOD14A1 pixels at 1\,km has fire-mask class~9, which marks high-confidence fire~\cite{giglio2016collection,giglio2021mod14a1}.
The 18 weather channels are daily means, maxima and sums over the 24 hourly steps of ERA5-Land~\cite{munozsabater2021era5land} from 00 to 23 UTC, and bilinear interpolation maps them from $0.1^\circ$ to the grid.
Vapor pressure deficit (VPD) follows from daily mean temperature and dew point.

We compute the six indices of the FWI System~\cite{vanwagner1987development} with FireMPC's implementation~\cite{firempc2026code} on the ERA5-Land grid.
FireMPC starts the recursion every year on March~1 from the standard values Fine Fuel Moisture Code (FFMC)~85, Duff Moisture Code (DMC)~6 and Drought Code (DC)~15 and runs it through October~31~\cite{firempc2026code}. Since our seasons begin on April~1 and end in November, we start from the same values on January~1 of the year before each season (January~1, 2023 for 2024--2026) and run the recursion through every day, which gives every season at least 15 months of spin-up.

FireMPC masks the MODIS surface channels by their quality bands, merges Terra and Aqua and fills remaining gaps with the most recent earlier observation~\cite{mpcfire2025,firempc2026code}.
We follow this processing, in which MCD denotes the merged Terra (MOD) and Aqua (MYD) products, namely the land surface temperature MCD11A1~\cite{wan2021mod11a1,wan2021myd11a1}, the surface reflectance MCD09GA~\cite{vermote2021mod09ga,vermote2021myd09ga}, the brightness temperature MCD09CMG~\cite{vermote2021mod09cmg,vermote2021myd09cmg} and the leaf area index MCD15A3H~\cite{myneni2021mcd15a3h}.
MCD11A1 and MCD09GA choose the sensor by quality flag, MCD09CMG takes Terra and otherwise Aqua, and each pixel keeps its last valid value from at least the preceding 60 days (30 days for MCD09CMG). MCD15A3H takes the newest 4-day composite and fills its gaps from earlier ones.
MCD11A1 and MCD09GA then average, as FireMPC does, a $10\times10$ window of 1\,km values made of the pixel's own $5\times5$ block and the blocks to its north, west and north-west, if at least 50 are valid.

\begin{table*}[!t]
  \centering
  \footnotesize
  \begin{tabular}{@{}lrlp{0.43\textwidth}@{}}
    \toprule
    Channels & Count & Source & Processing \\
    \midrule
    Fire & 1 & MOD14A1 (Terra), 1\,km & fire-mask class 9; maximum over the pixel's $5\times5$ 1\,km pixels \\
    Weather & 18 & ERA5-Land, hourly, $0.1^\circ$ & 11 daily means, 2 maxima, 5 sums over 00--23\,UTC; bilinear \\
    Fire weather & 6 & ERA5-Land & FFMC, DMC, DC, ISI, BUI, FWI; daily recursion from January~1 of the previous year (2023 for 2024--2026) \\
    Vapor pressure deficit & 1 & ERA5-Land & Tetens' formula from daily mean temperature and dew point \\
    Vegetation indices & 2 & MOD09GA, MYD09GA & normalized difference and enhanced vegetation index (NDVI, EVI) from the reflectance codes \\
    LAI, FPAR & 2 & MCD15A3H, 4-day, 500\,m & leaf area index and fraction of absorbed photosynthetically active radiation, quality-filtered mean per pixel; newest composite, earlier ones fill gaps \\
    Surface reflectance & 4 & MOD09GA, MYD09GA, 500\,m & bands 1, 2, 3, 7; clouds removed; sensor by quality flag; fill; $10\times10$ mean \\
    Land surface temperature & 4 & MOD11A1, MYD11A1, 1\,km & day and night temperature, emissivity in bands 31, 32; sensor by quality flag; fill; $10\times10$ mean \\
    Brightness temperature & 4 & MOD09CMG, MYD09CMG, $0.05^\circ$ & bands 20, 21, 31, 32; Terra, else Aqua; fill; bilinear \\
    \midrule
    Static & 13 & GHSL, WorldPop, MERIT DEM, MCD12Q1 & substitutes for \datasetPrev{}'s layers, quantile-mapped to its codes; land cover as is \\
    \bottomrule
  \end{tabular}
  \caption{Channels of \dataset{}, in the order and with the encoding of \datasetPrev{}.
  Fill: each pixel of the source grid keeps its last valid value.
  $10\times10$ mean: mean of the valid 1\,km values in the window of the pixel's $5\times5$ block and the blocks to its north, west and north-west, if at least 50 are valid.}
  \label{tab:supp_dataset_channels}
\end{table*}

\paragraph{Static Channels.}
The FireMPC code derives the 13 static channels of \datasetPrev{} from the ASTER global elevation model, OpenStreetMap, WorldPop and MCD12Q1~\cite{mpcfire2025,firempc2026code}, with extracts and normalizations that we could not reproduce exactly.
We therefore build open substitutes with one recipe for Canada and Europe and use them only in \dataset{}, whereas all Canadian experiments keep the released static channels.
The distances to roads, power lines and buildings become distances to built-up land at three thresholds of the built-up surface of the Global Human Settlement Layer (GHSL) of 2020~\cite{pesaresi2023ghsbuilts}, the distance to water a distance to the MCD12Q1 water class, and population the WorldPop estimate for 2020~\cite{tatem2017worldpop}.
Elevation, slope, aspect (sine and cosine), hillshade, topographic position ($11\times11$ pixels) and a slope-based wetness index come from MERIT DEM~\cite{yamazaki2017merit}, and land cover from MCD12Q1 for 2024~\cite{friedl2022mcd12q1}.
For each continuous channel, a monotone map matches the quantiles of the substitute over Canadian land to those of \datasetPrev{}'s codes. Applied to Europe, it places the substitutes on \datasetPrev{}'s code scale, and values beyond Canada's range take the extreme codes.
The static channels are the same in every season.

\paragraph{Gaps and Quality Control.}
For every day and every daily channel except fire, we flag days on which code 255 covers more than half of the area or zeros cover more than 99\,\% of it.
For ERA5-Land's snow cover, we flag only days with snow on less than 1\,\% of the area.
On each of the 240 days without a fire pixel in the forecast area, we measure the coverage of MOD14A1, the share of valid pixels of any class (cloud included) in the box of the grid, which holds 21.4 million MOD14A1 pixels at 1\,km.
Terra's MODIS delivered no data from October~11 to~22, 2022, and covered 14\,\% of the box on October~23. On these 13 days, a zero in the fire channel does not mean that no fire burned.
On 16 days (May~11 and August~29 to September~4, 2024, and September~14 to~21, 2026), the Earth Engine copy of MOD14A1 is empty or nearly so (0.8\,\% coverage on May~11), while NASA's archive holds the observations.
For these days we read the files from NASA's archive and sample them onto the 1\,km grid as Earth Engine does. On nine days held by both copies, their fire pixels agree everywhere.
All other days without fire have at least 99.9\,\% coverage.
Overall, $5.2\cdot10^{-5}$ of the land pixel-days of the 22 seasons hold a fire (100{,}044 fire pixel-days in total).

\paragraph{Format and Split.}
Each season is one array of $218\times835\times1025\times42$ codes (7.8\,GB for a season of 218 days) together with the static channels and the masks, in the same layout as our Canadian datacube, so that one loader reads both. Compressed, the 22 seasons take 82\,GB.
For event times and censoring as in \cref*{eq:survival} of the main paper, a season ends on November~4 (October~31 in 2026).
Like the temporal split of \datasetPrev{}, \dataset{} trains on 2005--2019, validates on 2020--2022 and tests on 2023--2025 (\cref{supp:setup}).

\subsection{Experimental Setup Details}
\label{supp:setup}
\paragraph{\dataset{}.}
We compute the 42 daily channels of \dataset{} from the same source data as \datasetPrev{} and replace the 13 static channels, whose processing we could not reproduce, with substitutes from open global datasets (\cref{supp:dataset}).
Training uses 2005--2019, validation 2020--2022 and testing 2023--2025, and we draw 4{,}347, 6{,}765 and 15{,}000 samples with the sampling of FireMPC, one positive per two negatives.

\paragraph{Target Day of the FireMPC Protocol.}
Each released sample stores a sequence of daily rasters for one patch.
In the released samples, the positives show fire on the last stored day and the negatives do not (\cref{supp:results:selection}), so this day carries the label by which the samples were selected.
We therefore define the target day $D$ as the day after the last stored day and take the 30 input days that end $\Delta t+1$ days before $D$.
With this convention, our reimplemented 3D U-Net reaches a PR-AUC of 0.669 at $\Delta t=1$, close to the reported 0.678, and 0.589, 0.554 and 0.489 at $\Delta t=7$, 15 and 30.

\paragraph{Weather Forecast.}
We use the control run of GEFSv12 issued at 0:00 Coordinated Universal Time on day $L+1$, aggregate it to daily values of 12 variables (mean and extreme temperature and humidity, wind, precipitation, radiation, soil moisture, pressure, snow) and interpolate it bilinearly from $0.5^\circ$ to the datacube grid.
The datacube stores weather and fire-weather indices as 8-bit codes.
A linear map per channel and forecast day, fitted on the validation landmarks of 2021--2022, therefore converts the forecast, together with the state on day $L$, into the code units of the datacube, and its running mean over the forecast days carries the moisture codes of the FWI System forward.
During training, the forecast days come from the ERA5-Land and fire-weather channels of the datacube, and at test time only from GEFSv12.

\paragraph{Calibration.}
Within 100 days, the training landmarks contain about 11 times more fire per pixel than the random test landmarks (0.086 against 0.0077) and about 5.5 times more per $13\times13$ patch (0.534 against 0.097), which biases the raw probabilities of every model trained on them.
Unless a caption states otherwise, C$^{td}$ and IBS therefore follow the same recalibration on the 50{,}000 validation landmarks of each split, which lie in 2020--2022 on the temporal split.
It maps the cumulative hazard $\Lambda=-\log S$ to $e^{\alpha}\Lambda^{\beta}$ with $\alpha$ and $\beta>0$ fitted by the survival likelihood, so the map keeps every non-increasing curve non-increasing and preserves the ranking at each horizon.
The censoring times of the random landmarks are fixed in advance, so C$^{td}$ and IBS need no inverse-probability-of-censoring weights.
Isotonic regression under the FireMPC protocol uses the 6{,}765 \datasetPrev{} validation samples.

\paragraph{Compute.}
On one NVIDIA RTX PRO 6000 GPU, training takes about 0.5\,h per seed for \survmodel{}, about 2.7\,h per seed for \neuralmodel{} and about 4\,min per network for the 3D U-Net.

\subsection{Architecture and Training of \survmodel{}}
\label{supp:stslh}
\paragraph{Training Landmarks and Optimization.}
Half of the 240{,}000 training landmarks lie at random land pixels and days, and half lie 1--100 days before a randomly drawn MODIS fire pixel-day.
AdamW uses 500 linear warm-up steps, weight decay 0.05 and gradient clipping at norm 1 in bfloat16 mixed precision.
\survmodel{} and \neuralmodel{} train for ten epochs of 3{,}000 steps at batch size 32, and we evaluate the exponential moving average of the weights (decay 0.999) at the last step without selecting a model.
In \neuralmodel{}, the kernel strength $b_0$ and width $s$, the weights of the two weather terms and the burn-duration parameters receive no weight decay.
The encoder has four attention heads and dropout 0.1.
Divided space--time attention attends to 1.0\,M instead of 25.7\,M token pairs per block for joint attention (\cref*{sec:method:backbone} of the main paper).
\Cref{tab:supp_hparams} lists all hyperparameters and parameter counts.

\paragraph{Encoder.}
A stem of two $3\times3$ convolutions, each followed by group normalization and a sigmoid linear unit (SiLU), embeds every day separately and yields one token of width $d=64$ per pixel and day, \ie $30\times169$ tokens.
The encoder adds learned spatial and temporal position embeddings and a linear projection of the sine and cosine of the day of year to every token.
Four pre-norm transformer blocks with four attention heads then apply self-attention across the 169 pixels of each day, self-attention across the 30 days of each pixel and a multilayer perceptron (MLP) of width $4d$ with Gaussian error linear units (GELU).
For every pixel, a linear projection of the token of day $L$, concatenated with the temporal mean of its tokens, gives $\mathbf z_i$.

\paragraph{Heads.}
All heads map the same tokens and train with the survival likelihood of \cref*{eq:survival} of the main paper, except where stated.
The logistic-hazard (LH) head predicts one logit per day $t=1,\dots,100$.
The Bernstein head is a transformation model with a Bernstein polynomial of degree 12 on $[0,100]$ days and a logistic link~\cite{campanella2025flexible}.
The Cox head~\cite{katzman2018deepsurv} predicts one risk score and trains with the partial likelihood within each batch, for which we use Breslow ties, and we obtain its baseline hazard after training with the Breslow estimator on training landmarks.
DeepHit~\cite{lee2018deephit} predicts a distribution over the days $1,\dots,100$ with a softmax, to which we add a class ``after day 100'', and trains with $0.2$ times the likelihood plus $0.8$ times its ranking loss with $\sigma=0.1$.
The sigmoid head predicts $P(T\le\tau_k)$ separately for $\tau_k\in\{2,7,8,16,30,31,100\}$ days with binary cross-entropy, and nothing enforces monotonicity across $\tau_k$.
The patch hazard follows from a learned query that attends over the 169 tokens, with the same head type as the pixels.

\paragraph{Forecast Encoder.}
For each known forecast day, a $3\times3$ convolution with group normalization and SiLU embeds the 25 weather and fire-weather channels, and an MLP maps this embedding plus a learned embedding of the forecast day.
A linear layer, initialized at zero, maps the mean and the maximum over the $k$ known days to an increment of $\mathbf z_i$.
During training, we draw $k$ uniformly between zero and the number of available days, at most 30, so that the same model also forecasts with partial or no knowledge of future weather, and the datacube supplies the weather. At test time, the GEFSv12 forecast supplies it (\cref*{sec:setup} of the main paper).

\begin{table}[t]
  \centering
  \footnotesize
  \setlength{\tabcolsep}{4pt}
  \begin{tabular}{@{}ll@{}}
    \toprule
    Setting & Value \\
    \midrule
    Input & 30 days, $13\times13$ pixels, 55 channels \\
    Encoder & $d=64$, 4 blocks, 4 heads, dropout 0.1 \\
    Horizon & $H=100$ days \\
    Optimizer & AdamW, learning rate $3\cdot10^{-4}$, weight decay 0.05 \\
    Schedule & 500 warm-up, 10 epochs of 3{,}000 steps \\
    Batch & 32 landmarks, gradient clipping at norm 1 \\
    Precision & bfloat16 mixed precision \\
    Weights & exponential moving average 0.999, last step \\
    Seeds & 3 per configuration, from scratch \\
    Training data & 240{,}000 landmarks (half random, half fire) \\
    Parameters & \survmodel{} 387{,}080, \neuralmodel{} 374{,}554 \\
    Encoder parameters & 357{,}248 in both variants \\
    \midrule
    \multicolumn{2}{@{}l}{\emph{Neural operator head (\neuralmodel{})}} \\
    Neighborhood & $K=11$, observed window $23\times23$ \\
    Fourier kernel & $|m_x|,|m_y|\le4$ (81 basis functions), $\ell=80$\,km \\
    Coefficient net & 18 inputs, 16 hidden (GELU), 81 outputs \\
    Initialization & $b_0=\log0.05$, $s=7.5$\,km (1.5 pixels), $g\equiv0$ \\
    No weight decay & $b_0$, $s$, weather level, burn duration \\
    Loss weights & patch 1, pixel 1, region 1 \\
    Region term & $16\times16$ receivers, window stride 4, 30 days \\
    \bottomrule
  \end{tabular}
  \caption{Hyperparameters. The upper block applies to \survmodel{}, \neuralmodel{} and all head and encoder variants.}
  \label{tab:supp_hparams}
\end{table}

\paragraph{Head and Encoder on the Temporal Split.}
\Cref{tab:supp_ablation_heads} reports, for the head and encoder variants of \cref{tab:arch} on the temporal split, all four $\Delta t$ of the FireMPC protocol together with C$^{td}$ and IBS on 100{,}000 random landmarks of 2023--2025, and adds a logistic hazard with a binary cross-entropy on $F_i(\tau)$ at $\tau\in\{1,7,14,30\}$ (weight 1). This term changes the PR-AUC by at most 0.004 and lowers the IBS from 0.0456 to 0.0452.
These C$^{td}$ and IBS values use the probabilities without recalibration. After recalibration, \survmodel{} keeps its C$^{td}$ of 0.891 and reaches an IBS of 0.0458 (\cref*{tab:no} of the main paper).
With censoring at 30 days, the survival curves that we interpolate from the four U-Net networks of the FireMPC protocol, with support points at $\tau=2$, 8, 16 and 31, a running maximum and linear interpolation from the origin, reach a C$^{td}$ of 0.825 and an IBS of 0.0291 on the 100{,}000 random test landmarks of 2023--2025, against 0.906 and 0.0231 for \survmodel{} under the same censoring.

\begin{table}[t]
  \centering
  \footnotesize
  \setlength{\tabcolsep}{2.9pt}
  \begin{tabular}{@{}lccccccc@{}}
    \toprule
    & \multicolumn{4}{c}{PR-AUC$\uparrow$ at $\Delta t$} & & & \\
    \cmidrule(lr){2-5}
    Variant & 1 & 7 & 15 & 30 & C$^{td}\uparrow$ & IBS$\downarrow$ & Mon. \\
    \midrule
    \survmodel{}                         & .778 & .680 & .611 & .543 & .891 & .0456 & \checkmark \\
    \midrule
    \multicolumn{8}{@{}l}{\emph{Head (encoder of \survmodel{})}} \\
    Bernstein~\cite{campanella2025flexible} & .770 & .683 & .611 & .542 & .887 & .0561 & \checkmark \\
    Cox~\cite{katzman2018deepsurv}          & .762 & .674 & .607 & .544 & .883 & .0643 & \checkmark \\
    DeepHit~\cite{lee2018deephit}           & .777 & .684 & .613 & .545 & .903 & .0872 & \checkmark \\
    Sigmoid per horizon            & .773 & .681 & .615 & .536 & .894 & .0481 & 20.8\,\% \\
    LH + horizon BCE               & .775 & .682 & .615 & .543 & .893 & .0452 & \checkmark \\
    \midrule
    \multicolumn{8}{@{}l}{\emph{Encoder (logistic-hazard head)}} \\
    Joint attention                & .771 & .678 & .612 & .536 & .891 & .0456 & \checkmark \\
    Local temporal attention       & .776 & .675 & .606 & .538 & .891 & .0455 & \checkmark \\
    3D stem                        & .775 & .680 & .613 & .548 & .892 & .0459 & \checkmark \\
    Width $d=128$                  & .776 & .674 & .609 & .536 & .891 & .0456 & \checkmark \\
    U-TAE~\cite{garnot2021panoptic}         & .774 & .686 & .616 & .545 & .890 & .0453 & \checkmark \\
    ConvLSTM~\cite{shi2015convolutional}    & .764 & .674 & .612 & .538 & .889 & .0466 & \checkmark \\
    \bottomrule
  \end{tabular}
  \caption{Ablation of head and encoder of \survmodel{} on the temporal split, means over three seeds.
  PR-AUC: FireMPC protocol as in \cref*{tab:firempc} of the main paper.
  C$^{td}$, IBS: patch curves on 100{,}000 random landmarks of 2023--2025, probabilities without recalibration.
  Mon.: \checkmark\ if every predicted curve $F_\mathcal{P}(\tau)$ is non-decreasing by construction, otherwise the share of random landmarks with a decrease.
  For comparison, the reimplemented 3D U-Net reaches a PR-AUC of .669, .589, .554 and .489 at the four $\Delta t$ (\cref*{tab:firempc} of the main paper).}
  \label{tab:supp_ablation_heads}
\end{table}

\subsection{Baselines}
\label{supp:baselines}
\paragraph{Features and Hazard Construction.}
The tabular and literature models use 57 features per landmark, standardized with the training mean and standard deviation. They comprise the mean over the last 7 input days of the 53 channels of the center pixel other than the fire mask and land cover, $\log(1+n)$ with the number $n$ of fire pixel-days in the patch over the 30 input days, an indicator of fire in the center pixel within the last 7 days, and the sine and cosine of the day of year.
Values of 255 of the Fire Weather Index (FWI) and the Initial Spread Index (ISI) on all 30 input days mark missing data and enter as missing.
Except for the Cox, Weibull and XGBoost models, which are exact to the day, the models fit a person-period hazard, analogous to the daily logistic occurrence models of Nadeem \etal~\cite{nadeem2020mesoscale}. For each landmark and interval $(0,1]$, $(1,7]$, $(7,14]$, $(14,30]$, $(30,60]$ and $(60,100]$ days, a Bernoulli outcome indicates fire in the interval given no fire before its start, and the daily hazard is constant within an interval.
All models fit 120{,}000 random landmarks of 2000--2019 at natural prevalence and tune on a holdout of 20\,\% of them.
On \dataset{}, the FWI model, gradient boosting and IPCW boosting fit 120{,}000 random landmarks of 2005--2019 in the same way.
Kaplan--Meier estimates~\cite{kaplan1958nonparametric}, overall and conditional on fire in the input window, provide base rates.

\paragraph{Reference Scores.}
Persistence scores a patch by its mean number of fire pixels per day over the 30 input days and needs no training.
Climatology is a logistic regression on the historical fire frequency at the location of the patch and on the day of year, fitted on the training samples of the FireMPC protocol of each split.
For both, we report only the PR-AUC. \Cref{supp:results:firemap} defines the distance buffer, which serves as the reference score of the fire maps.
Logistic regression on window fire fits, separately for each $\Delta t$, a logistic regression on seven log-transformed fire statistics of the 30-day input window to the \datasetPrev{} training samples.
The statistics are the share of input days with fire in the patch and at the center pixel, the mean number of fire pixels per day, fire and the number of fire pixels on the last input day, the inverse $1/(1+d)$ of the number $d$ of days since the last fire day, and fire anywhere in the window.

\paragraph{Fire-Danger Indices and Tabular Models.}
The FWI model regresses the interval outcome logistically on the FWI of the center pixel on day $L$, a missing-value indicator, interval indicators and their interaction with FWI. The FWI System components model uses all six indices, namely FFMC, DMC, DC, ISI, the Buildup Index (BUI) and FWI.
Logistic regression uses all 57 features with interval indicators.
Gradient boosting uses scikit-learn's histogram-based classifier on the features and the interval index with 400 iterations, learning rate 0.05 and 31 leaves.

\paragraph{Literature Models.}The lasso model is an $L_1$-penalized person-period logistic regression as in the daily occurrence models for British Columbia~\cite{nadeem2020mesoscale}, with the penalty chosen on the holdout from $C\in\{0.003,\dots,10\}$.
The generalized additive model (GAM) approximates the per-feature smooth functions of the logistic GAMs in~\cite{preisler2004probability,woolford2021ontario} with $L_2$-penalized cubic B-splines in the person-period regression. Unlike the original models, it has no spatial smooth term.
The Cox model~\cite{morin2015survival,tremblay2018survival} uses Breslow ties, a Breslow baseline hazard and a ridge penalty, and the Weibull model maximizes the interval-censored likelihood of $(t-1,t]$.
The model with inverse-probability-of-censoring weights (IPCW)~\cite{vock2016adapting} trains one gradient-boosting classifier per horizon with weights from the Kaplan--Meier estimate of censoring, calibrates each horizon isotonically on the holdout and takes a cumulative maximum across horizons for a monotone curve, similar to gradient-boosting survival entries of the Women in Data Science (WiDS) Datathon 2026~\cite{wids2026}.
The XGBoost accelerated-failure-time (AFT) model~\cite{barnwal2022survival} uses a log-normal distribution with interval censoring, learning rate 0.05 and depth 6, with the scale chosen from $\{0.5,1,2,4\}$ on the holdout.
Under the FireMPC protocol, every row of our evaluation in \cref*{tab:firempc} of the main paper and \cref{tab:supp_firempc_a} with F1, ECE or Brier score follows an isotonic regression of $F_\mathcal{P}(\Delta t+1)$, fitted on the \datasetPrev{} validation samples.

\paragraph{Statistical Spread Models.}
The linear spread model has the hazard of \cref*{eq:spread} of the main paper with one kernel logit per offset and replaces the encoder by one linear layer on 113 features per pixel, namely the 55 channels on day $L$, their means over the last 7 input days, $\log(1+n)$ with the number of fire days in the input window and the sine and cosine of the day of year.
Ignition, kernel and burn duration are then linear in the features on the logit scale, which extends the log-linear endemic and epidemic predictors of endemic--epidemic models~\cite{meyer2017spatiotemporal}.
The Hawkes model after Xu \etal~\cite{xu2023spatiotemporal} keeps this structure but freezes the dependence of kernel and burn duration on the features. Its kernel depends only on the offset, and sources decay geometrically with one global rate.
It deviates from the original in three points. A translation-invariant kernel replaces one coefficient per pair of 36 fixed cells, which does not transfer to patches across Canada. The multiplicative link of \cref*{eq:spread} of the main paper replaces the additive intensity, which agrees for small rates. The covariates enter only the base rate, through a logistic link, instead of scaling the whole intensity.
Both models train with the protocol of \survmodel{} and three seeds.

\paragraph{Cellular Automata from the Literature.}
We reimplement PyTorchFire~\cite{xia2025pytorchfire} after its released code (version 1.1.1).
In its automaton, a burning cell ignites each of its eight neighbors with a probability that grows with vegetation, wind alignment and slope, and it keeps burning with probability 0.3 per step.
Gradient descent fits the ignition probability $p_h$ and the wind and slope coefficients to the observed fire masks of one fire, as in the original calibration.
We calibrate these parameters on the fire history before the landmark of each validation fire and use their median.
The original lower bound of 0.2 on $p_h$ lets the automaton overestimate the burned area on our 5\,km grid, so we remove it, and we choose the number of automaton steps per day from $\{1,2,4\}$ on the validation fires.
The patch score is the share of 64 Monte Carlo paths in which a pixel of the patch burns between the landmark and the target day.

We also reimplement the neural-parameterized cellular automaton of Zhenirovskyy \etal~\cite{zhenirovskyy2026neural} after its public code.
A multi-scale convolutional network predicts the ignition and spread parameters of a mean-field automaton with the states unburned, burning and burned, and the five loss terms of the original compare the simulated with the observed burned area.
We train it on 560 fires of the training years, select the checkpoint on the validation fires and compare two settings, 50 microsteps per day with a burn duration of 10 as in the original code and 10 microsteps with a burn duration of 15.
The patch score is one minus the product of the no-burn probabilities of its pixels.

Both automata start from the fire observed in the $23\times23$ window around the patch up to the landmark and receive the wind of the landmark day for all forecast days, like the models without weather in \cref*{tab:firempc} of the main paper.
Static inputs exist only on the $13\times13$ patch, so we continue them to the window by repeating the border values.
For each automaton, we report the variant with the highest mean validation PR-AUC over $\Delta t$ among the variants that use no weather after the landmark, also for the choice of the steps per day, and apply the same isotonic regression as for the other baselines.
On the validation fires, this selects the calibrated PyTorchFire with two steps per day and the setting with 10 microsteps for the neural-parameterized automaton.
Neither automaton can ignite a pixel away from burning pixels, so a patch without fire in its window keeps a score of zero.

\paragraph{Video Encoders.}The U-Net with temporal attention encoder (U-TAE)~\cite{garnot2021panoptic} and the convolutional long short-term memory network (ConvLSTM)~\cite{shi2015convolutional} replace the encoder of \survmodel{} and keep its heads, losses and training.
With their heads, U-TAE and ConvLSTM have 0.38\,M and 0.43\,M parameters, close to the 0.39\,M of \survmodel{}.
To fit $13\times13$ patches at this size, U-TAE uses three instead of four stages with widths 32, 48 and 64, eight attention heads, a model width of 128, $3\times3$ strided convolutions, group normalization in the decoder and the input day instead of the acquisition date as positional encoding.
ConvLSTM keeps the encoder of two stacked layers with $3\times3$ kernels, peephole connections and a hidden width of 48, and its last hidden state serves as the token.
Both encoders receive the sine and the cosine of the day of year as two constant input channels.

\paragraph{3D U-Net.}\looseness=1 Our 3D U-Net~\cite{cicek2016unet}, the architecture listed as UNet3D in~\cite{mpcfire2025}, trains one network per $\Delta t$ and seed on the \datasetPrev{} training samples of the respective split and keeps the weights with the lowest loss on the validation samples of this split. On the temporal split, these are the 4{,}347 released training samples and the 6{,}765 released validation samples.

\paragraph{Standalone Fourier Neural Operator.}
The standalone FNO~\cite{li2021fourier} replaces both the encoder and the head of \survmodel{} and contains no transformer block.
On the $23\times23$ window, with all features inside the patch and only fire in the surrounding ring, it lifts the 55 channels of day $L$, the mean weather of the last seven days, the fire of all 30 input days and the day of year pointwise to 48 features, applies four Fourier layers with the 12 lowest modes per axis on a zero-padded domain of 320\,km, and projects pointwise to the logits of the 100 daily hazards of every pixel.
A second head maps the mean and the maximum of the features over the patch to the patch hazards.
It trains with the survival likelihood, landmarks and region term of \neuralmodel{}, without teacher forcing, and predicts all forecast days at once without a rollout.
\looseness=1 The cross-entropy variant keeps architecture and data but predicts the logit of $F_i(t)$ for each day $t=1,\dots,100$ independently and trains with the mean binary cross-entropy against fire up to day $t$, leaving out the days after censoring, so nothing keeps its curve non-decreasing.
On the 100{,}000 random test landmarks of 2023--2025, the uncalibrated center-pixel curve of each seed decreases on at least one of the 100 days for 99.2 to 99.8\,\% of the landmarks and by more than 0.001 for 13 to 16\,\%.

\subsection{Details of the Neural Operator}
\label{supp:spread}
\paragraph{Spatial Coupling.}
In the head of \neuralmodel{}, fire after $L$ raises the hazard of the neighboring pixels through the learned kernel, whereas the heads of \survmodel{} treat the pixels independently.
\neuralmodel{} has 374{,}554 parameters and \survmodel{} 387{,}080 (\cref{tab:supp_hparams}). On the temporal split, every seed of \neuralmodel{} exceeds every seed of \survmodel{} at $\Delta t=7$ and 15 (\cref{supp:results:no}), and on \dataset{} without weather after the landmark, \neuralmodel{} leads \survmodel{} at every $\Delta t$ by 0.020 to 0.051 (\cref{tab:supp_weather}).
The kernel coefficients follow the weather of each forecast day, and the GEFSv12 forecast raises the PR-AUC at $\Delta t=1$ by 0.031 for \neuralmodel{}, against 0.008 for \survmodel{} and 0.017 for the FNO (\cref*{tab:no} of the main paper).
The rollout of the coupled process sets the area of new fire, for which \neuralmodel{} without weather has a mean absolute log ratio of 0.53 at 30 days, against 5.33 for \survmodel{} and 1.96 for the FNO (\cref{tab:supp_firemap}).
The sum over sources is a learned kernel integral operator in physical coordinates, the layer that defines neural operators~\cite{li2021fourier,kovachki2023neural}, and we train and test it only on the 5\,km grid of both datasets.

\paragraph{Physical Basis.}
Mandel \etal~\cite{mandel2008wildland} describe the temperature $\Theta$ and the fuel fraction $\phi$ of a fire layer by a reaction--convection--diffusion equation coupled to a fuel equation,
\begin{align}
  \frac{\partial \Theta}{\partial t}={}&\nabla\!\cdot\!(\nu\nabla \Theta)-\vec v\cdot\nabla \Theta\nonumber\\
  &+C_A\bigl(\phi\,r(\Theta)-C_0(\Theta-\Theta_a)\bigr),\label{eq:rd_heat}\\
  \frac{\partial\phi}{\partial t}={}&-C_S\,\phi\,r(\Theta),\label{eq:rd_fuel}
\end{align}
with thermal diffusivity $\nu$, wind velocity $\vec v$, reaction coefficient $C_A$, ambient temperature $\Theta_a$, cooling coefficient $C_0$, fuel disappearance rate $C_S$ and a reaction rate $r(\Theta)$ of Arrhenius type that vanishes below a threshold temperature. Asensio and Ferragut~\cite{asensio2002wildland} analyze a model of this type with radiative heat transfer.
The cellular automaton of Alexandridis \etal~\cite{alexandridis2008cellular} replaces the equations with a rule on a grid, in which a burning cell ignites each neighbor with probability $p_\text{burn}=p_h(1+p_\text{veg})(1+p_\text{den})\,p_w\,p_s$, where $p_\text{veg}$ and $p_\text{den}$ depend on vegetation type and density, and $p_w$ and $p_s$ grow exponentially with the wind and slope components along the direction of spread.
\looseness=1 On a daily grid, diffusion and advection in \cref{eq:rd_heat} carry heat from a burning cell into a neighborhood whose shape, for constant coefficients, is the Gaussian Green's function shifted by the wind. \Cref*{eq:kernel} of the main paper starts from the isotropic Gaussian, and the Fourier correction of \cref*{eq:fourier} of the main paper can stretch and shift it with the local wind and fire weather.
The product over sources in \cref*{eq:spread} of the main paper corresponds to independent ignition attempts as in the automaton.

\paragraph{Sources and Burn Duration.}
The burn duration $D_j(u)$, the probability that fire in pixel $j$ is still active $u$ days after its ignition, equals 1 for $u=0$ and $q_j\exp\bigl(-(u/\eta_j)^{\gamma}\bigr)$ for $u\ge1$. Heads predict the level $q_j\in(0,1)$ and the time scale $\eta_j$ from the token and the vegetation channels, and all pixels share the shape $\gamma$.
Each active-fire detection $o_j(u)\in\{0,1\}$ on an input day $u$ acts as a separate source, $b_j^\text{obs}(t)=1-\prod_{u}\bigl(1-o_j(u)\,D_j(t-u)\bigr)$.
The $23\times23$ window extends the patch by the kernel radius of five pixels, and its outer pixels have no token and use the patch mean of $\log D_j$.
The center of the kernel, $j=i$, acts only on fire observed up to $L$ and models the persistence of a pixel that burns at $L$. After $L$, the first fire of a pixel ends its time at risk.
Weather enters the ignition and kernel logits through two additional linear terms on the 25 weather and fire-weather channels of the receiver.

\paragraph{Kernel Conditioning.}
The coefficient network of \cref*{eq:fourier} of the main paper receives, for each receiver and day, the 10\,m wind vector, the wind speed, ISI and BUI decoded from the 8-bit codes of the datacube, a one-hot code of five fuel types derived from the land cover classes of the International Geosphere--Biosphere Programme and an eight-dimensional projection of $\mathbf z_i$.
We clip the correction $g_{it}$ to $[-6,6]$.
The kernel covers offsets up to $\pm25$\,km on the 5\,km grid.

\paragraph{Learning Terms.}
For the pixel likelihood, teacher forcing inserts the observed first-fire times $T_j$ of all pixels in the $23\times23$ window as sources, $b_j(t)=D_j(t-T_j)$ for $t\ge T_j$, so that $\mathcal L_i$ is the likelihood of $T_i$ given the observed fire around $i$.
The region term samples a region around a fire event of the training years, predicts the fields with overlapping $13\times13$ windows at stride 4, averages the predictions of all windows that contain a pixel and evaluates one teacher-forced state for the whole region.
Its likelihood averages the first-fire likelihood of $16\times16$ receivers over the days $1,\dots,30$, censored at day 30, on land pixels without fire in the 30-day input window.
The training loss is the unweighted sum $\mathcal L_\mathcal{P}+\mathcal L_i+\mathcal L_\mathcal{R}$ of \cref*{sec:method:training} of the main paper, in which the pixel term $\mathcal L_i$ is averaged over the pixels of $\mathcal P$.
The mean-field rollout at test time uses $\bar b_j(t)=\sum_{u\le t}f_j(u)\,D_j(t-u)$ with the first-fire probability $f_j(u)=S_j(u-1)\,h_j(u)$, and no loss term trains this rollout directly. The fire maps instead sample 100 Monte Carlo paths of the same coupled process (\cref{supp:results:firemap}).

\begin{figure*}[!tb]
  \centering
  \includegraphics[width=0.72\linewidth]{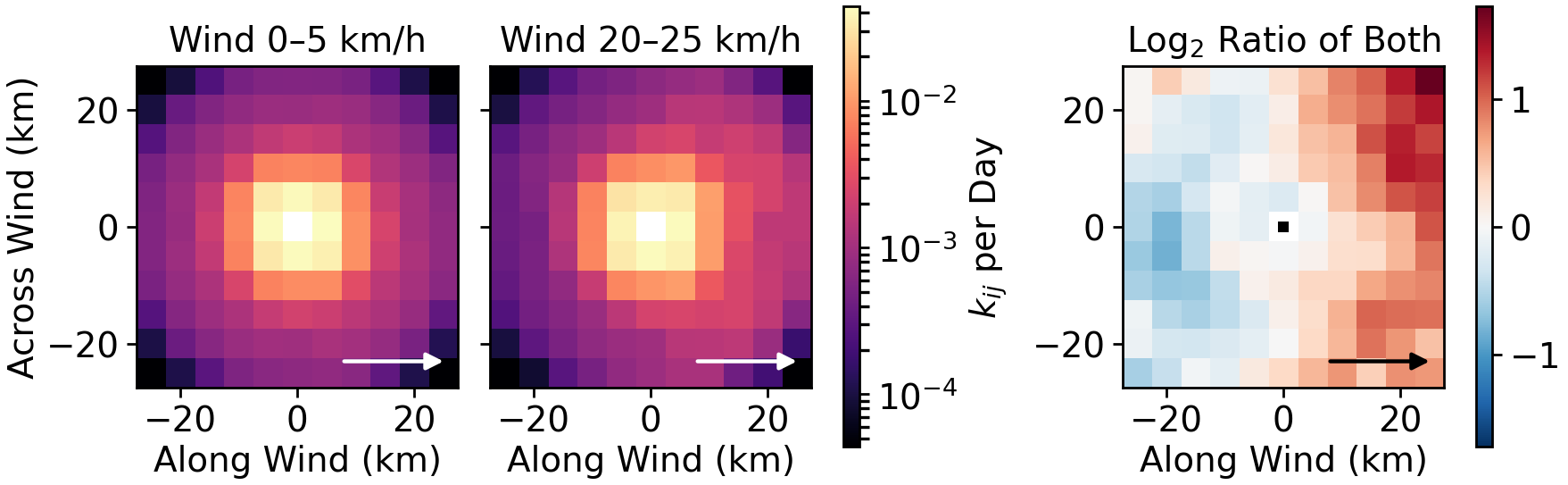}
  \caption{Learned kernel $k_{ij}$ of \neuralmodel{} in the frame of the wind at the receiver, averaged over the receivers of the 15{,}000 test samples of the temporal split and over three seeds.
  The arrows mark the wind direction, and the source lies at the origin.
  Left: mean kernel for a daily mean 10\,m wind below 5\,km/h and of 20--25\,km/h. Right: binary logarithm of their ratio.}
  \label{fig:supp_kernel}
\end{figure*}

\paragraph{Learned Kernel and Wind.}
\Cref{fig:supp_kernel} shows the kernel that \neuralmodel{} without weather after the landmark predicts for the 15{,}000 test samples of the temporal split at the landmark of $\Delta t=1$.
For every receiver pixel, we split the 120 offsets of its neighborhood into their components along and across its daily mean 10\,m wind on day $L$ and average the kernel over all receivers.
On the wind axis, the kernel 25\,km downwind of the source grows with every wind-speed bin and reaches 1.3, 1.4, 1.6 and 2.1 times its value below 5\,km/h at 5--10, 10--15, 15--20 and 20--25\,km/h.
At 20--25\,km/h, this factor lies between 1.7 and 2.7 for the three seeds, and 20\,km upwind the kernel falls to 0.6 times its value below 5\,km/h in every seed.
The kernel thus follows the wind at the receiver, and its asymmetry grows with the wind speed.
After training, the isotropic part has a strength of $1-\exp(-e^{b_0})=0.046$ and a width $s$ of 7.9 to 8.0\,km, and the burn duration has a shape $\gamma$ of 0.66 in all three seeds.

\subsection{All Models under the FireMPC Protocol}
\label{supp:firempc}
\Cref{tab:supp_firempc_a,tab:supp_firempc_b} extend \cref*{tab:firempc} of the main paper to all 13 networks reported for FireMPC~\cite{mpcfire2025} and all baselines of \cref*{sec:setup} of the main paper except the standalone FNO, which \cref{tab:supp_no} reports together with the other neural operators.
The reported rows give PR-AUC, F1, precision and recall with FWI-guided hard negative mining, converted from percent. They match the $\Delta t=1$ points of the horizon plot in~\cite{mpcfire2025}, which tabulates per-network values for no other horizon.
Our rows follow isotonic regression~\cite{zadrozny2002transforming}, fitted per model, $\Delta t$ and seed on the 6{,}765 \datasetPrev{} validation samples, and a threshold of 0.5.
The expected calibration error (ECE) uses 10 equal-width bins.
The tabular and literature models are single fits on landmarks of the datacube, logistic regression on window fire is a single fit per $\Delta t$ on the \datasetPrev{} samples, and gradient boosting on the \datasetPrev{} samples and the deep and statistical spread models are means over three seeds.
The two cellular automata are single runs of our reimplementations (\cref{supp:baselines}).
Isotonic regression maps different scores to the same probability, so PR-AUC uses the uncalibrated scores.

\paragraph{Threshold and Calibration Metrics.}
\neuralmodel{} reaches an F1 of 0.816, 0.702, 0.627 and 0.523 and exceeds the U-Net at every $\Delta t$.
Isotonic regression lowers the ECE of \neuralmodel{} at $\Delta t=1$ from 0.059 for the uncalibrated scores to 0.016.
\survmodel{} exceeds gradient boosting by 0.044, 0.004, 0.018 and 0.034 and IPCW boosting, the strongest of the six adapted literature models, by 0.048, 0.013, 0.014 and 0.035.
The Brier score of \neuralmodel{} (0.073, 0.105, 0.124 and 0.142) lies below that of the U-Net, the FWI model, gradient boosting, IPCW boosting and both automata at every $\Delta t$.
Neither cellular automaton can ignite a pixel away from burning pixels, so both assign a score of zero to every patch without fire in the surrounding $23\times23$ window before the landmark, including the patches in which fire starts after the landmark.

\paragraph{Training on the \datasetPrev{} Samples Only.}
\survmodel{}$^\ast$ trains only on the 4{,}347 \datasetPrev{} training samples, with the events observed up to the target day, and selects the checkpoint by the mean validation PR-AUC of the patch and its center pixel over the four $\Delta t$.
\neuralmodel{}$^\ast$ selects its checkpoint by the mean validation PR-AUC over the four $\Delta t$ as well.

\begin{table*}[!tp]
  \centering
  \footnotesize
  \setlength{\tabcolsep}{3.0pt}
  \begin{tabular}{@{}l cccc cccc cccc cccc@{}}
    \toprule
    & \multicolumn{4}{c}{PR-AUC$\uparrow$} & \multicolumn{4}{c}{F1$\uparrow$} & \multicolumn{4}{c}{ECE$\downarrow$} & \multicolumn{4}{c}{Brier$\downarrow$} \\
    \cmidrule(lr){2-5} \cmidrule(lr){6-9} \cmidrule(lr){10-13} \cmidrule(lr){14-17}
    Model & 1 & 7 & 15 & 30 & 1 & 7 & 15 & 30 & 1 & 7 & 15 & 30 & 1 & 7 & 15 & 30 \\
    \midrule
    \multicolumn{17}{@{}l}{\emph{Reported in~\cite{mpcfire2025}}} \\
    ConvLSTM              & .653 & -- & -- & -- & .711 & -- & -- & -- & -- & -- & -- & -- & -- & -- & -- & -- \\
    ConvNeXt              & .640 & -- & -- & -- & .707 & -- & -- & -- & -- & -- & -- & -- & -- & -- & -- & -- \\
    CrossLinear           & .657 & -- & -- & -- & .708 & -- & -- & -- & -- & -- & -- & -- & -- & -- & -- & -- \\
    GRU                   & .661 & -- & -- & -- & .710 & -- & -- & -- & -- & -- & -- & -- & -- & -- & -- & -- \\
    LSTM                  & .657 & -- & -- & -- & .684 & -- & -- & -- & -- & -- & -- & -- & -- & -- & -- & -- \\
    MambaHSI              & .651 & -- & -- & -- & .729 & -- & -- & -- & -- & -- & -- & -- & -- & -- & -- & -- \\
    S-Mamba               & .632 & -- & -- & -- & .648 & -- & -- & -- & -- & -- & -- & -- & -- & -- & -- & -- \\
    SwinTransformer3D     & .635 & -- & -- & -- & .700 & -- & -- & -- & -- & -- & -- & -- & -- & -- & -- & -- \\
    SwinUNETR             & .654 & -- & -- & -- & .705 & -- & -- & -- & -- & -- & -- & -- & -- & -- & -- & -- \\
    T4Fire                & .639 & -- & -- & -- & .691 & -- & -- & -- & -- & -- & -- & -- & -- & -- & -- & -- \\
    TimeSformer           & .657 & -- & -- & -- & .712 & -- & -- & -- & -- & -- & -- & -- & -- & -- & -- & -- \\
    TSMixer               & .673 & -- & -- & -- & .713 & -- & -- & -- & -- & -- & -- & -- & -- & -- & -- & -- \\
    3D U-Net              & .678 & -- & -- & -- & .714 & -- & -- & -- & -- & -- & -- & -- & -- & -- & -- & -- \\
    Mean of 13, computed            & .653 & -- & -- & -- & .702 & -- & -- & -- & -- & -- & -- & -- & -- & -- & -- & -- \\
    \midrule
    \multicolumn{17}{@{}l}{\emph{Our evaluation, isotonic regression}} \\
    3D U-Net (ours)          & .669 & .589 & .554 & .489 & .715 & .614 & .596 & .472 & .020 & .034 & .036 & .031 & .102 & .126 & .134 & .148 \\
    Persistence             & .734 & .614 & .496 & .373 & -- & -- & -- & -- & -- & -- & -- & -- & -- & -- & -- & -- \\
    Climatology             & .350 & .350 & .350 & .350 & -- & -- & -- & -- & -- & -- & -- & -- & -- & -- & -- & -- \\
    LR on window fire       & .756 & .627 & .505 & .383 & -- & -- & -- & -- & -- & -- & -- & -- & -- & -- & -- & -- \\
    FWI                      & .550 & .410 & .389 & .334 & .507 & .321 & .253 & .141 & .009 & .036 & .036 & .042 & .135 & .163 & .166 & .175 \\
    FWI System components    & .545 & .448 & .412 & .347 & .519 & .358 & .204 & .314 & .026 & .052 & .054 & .079 & .132 & .158 & .165 & .181 \\
    Logistic regression      & .728 & .651 & .574 & .478 & .774 & .658 & .523 & .414 & .027 & .030 & .036 & .033 & .087 & .115 & .135 & .155 \\
    Gradient boosting        & .734 & .676 & .593 & .509 & .801 & .695 & .611 & .499 & .024 & .031 & .036 & .038 & .078 & .109 & .130 & .147 \\
    Gradient boosting, \datasetPrev{} samples & .751 & .666 & .601 & .527 & .795 & .704 & .632 & .547 & .020 & .042 & .044 & .036 & .078 & .109 & .126 & .140 \\
    Lasso, person-period     & .725 & .645 & .571 & .478 & .763 & .653 & .542 & .415 & .021 & .028 & .036 & .032 & .088 & .117 & .136 & .156 \\
    GAM, person-period       & .714 & .635 & .564 & .466 & .708 & .632 & .549 & .395 & .020 & .015 & .021 & .021 & .093 & .117 & .133 & .153 \\
    Cox                      & .724 & .645 & .571 & .478 & .764 & .656 & .523 & .423 & .024 & .030 & .036 & .033 & .089 & .116 & .136 & .155 \\
    Weibull                  & .724 & .645 & .571 & .477 & .765 & .657 & .521 & .425 & .025 & .029 & .035 & .032 & .089 & .116 & .136 & .155 \\
    IPCW boosting            & .730 & .667 & .597 & .508 & .799 & .691 & .613 & .505 & .015 & .021 & .029 & .035 & .078 & .106 & .127 & .148 \\
    XGBoost AFT              & .728 & .654 & .579 & .500 & .755 & .611 & .516 & .287 & .020 & .021 & .016 & .030 & .087 & .116 & .132 & .148 \\
    Hawkes                   & .764 & .687 & .607 & .531 & .819 & .706 & .626 & .532 & .022 & .034 & .041 & .043 & .073 & .106 & .127 & .148 \\
    Linear spread            & .774 & .694 & .606 & .517 & .818 & .709 & .616 & .526 & .021 & .035 & .041 & .044 & .072 & .105 & .128 & .150 \\
    PyTorchFire              & .688 & .465 & .374 & .322 & .782 & .542 & .424 & .258 & .017 & .016 & .024 & .006 & .088 & .141 & .158 & .168 \\
    Neural-param.\ CA        & .687 & .461 & .369 & .317 & .783 & .543 & .416 & .279 & .015 & .015 & .022 & .006 & .087 & .141 & .158 & .168 \\
    \survmodel{}$^\ast$      & .764 & .684 & .621 & .539 & .810 & .665 & .643 & .562 & .023 & .035 & .039 & .038 & .074 & .108 & .123 & .142 \\
    \survmodel{}             & .778 & .680 & .611 & .543 & .813 & .688 & .583 & .528 & .019 & .035 & .037 & .047 & .074 & .108 & .126 & .144 \\
    \neuralmodel{}$^\ast$    & .775 & .700 & .625 & .533 & .813 & .705 & .635 & .551 & .023 & .033 & .042 & .055 & .073 & .104 & .124 & .148 \\
    \neuralmodel{}           & .776 & .698 & .621 & .540 & .816 & .702 & .627 & .523 & .016 & .027 & .036 & .034 & .073 & .105 & .124 & .142 \\
    \bottomrule
  \end{tabular}
  \caption{FireMPC protocol, all models: PR-AUC, F1, ECE and Brier score at $\Delta t\in\{1,7,15,30\}$, 15{,}000 test samples of 2023--2025.
  Reported rows: values reported for FireMPC~\cite{mpcfire2025}, $\Delta t=1$ only.
  Our rows: isotonic regression on the \datasetPrev{} validation samples, threshold 0.5, PR-AUC on the uncalibrated scores.
  \survmodel{}$^\ast$, \neuralmodel{}$^\ast$: trained only on the \datasetPrev{} training samples.
  Persistence, climatology and logistic regression (LR) on seven fire features of the input window: PR-AUC only (\cref{supp:baselines}).
  Gradient boosting, \datasetPrev{} samples: one model per $\Delta t$ on the \datasetPrev{} training samples, three seeds. Mean of 13, computed: our mean of the 13 reported values.}
  \label{tab:supp_firempc_a}
\end{table*}

\begin{table*}[!tp]
  \centering
  \footnotesize
  \setlength{\tabcolsep}{3.4pt}
  \begin{tabular}{@{}l cccc cccc@{}}
    \toprule
    & \multicolumn{4}{c}{Precision$\uparrow$} & \multicolumn{4}{c}{Recall$\uparrow$} \\
    \cmidrule(lr){2-5} \cmidrule(lr){6-9}
    Model & 1 & 7 & 15 & 30 & 1 & 7 & 15 & 30 \\
    \midrule
    \multicolumn{9}{@{}l}{\emph{Reported in~\cite{mpcfire2025}}} \\
    ConvLSTM              & .594 & -- & -- & -- & .884 & -- & -- & -- \\
    ConvNeXt              & .592 & -- & -- & -- & .878 & -- & -- & -- \\
    CrossLinear           & .580 & -- & -- & -- & .908 & -- & -- & -- \\
    GRU                   & .586 & -- & -- & -- & .903 & -- & -- & -- \\
    LSTM                  & .569 & -- & -- & -- & .858 & -- & -- & -- \\
    MambaHSI              & .610 & -- & -- & -- & .903 & -- & -- & -- \\
    S-Mamba               & .520 & -- & -- & -- & .862 & -- & -- & -- \\
    SwinTransformer3D     & .577 & -- & -- & -- & .890 & -- & -- & -- \\
    SwinUNETR             & .578 & -- & -- & -- & .904 & -- & -- & -- \\
    T4Fire                & .562 & -- & -- & -- & .896 & -- & -- & -- \\
    TimeSformer           & .583 & -- & -- & -- & .913 & -- & -- & -- \\
    TSMixer               & .600 & -- & -- & -- & .877 & -- & -- & -- \\
    3D U-Net              & .587 & -- & -- & -- & .913 & -- & -- & -- \\
    Mean of 13, computed            & .580 & -- & -- & -- & .891 & -- & -- & -- \\
    \midrule
    \multicolumn{9}{@{}l}{\emph{Our evaluation, isotonic regression}} \\
    3D U-Net (ours)          & .651 & .575 & .543 & .516 & .793 & .666 & .665 & .457 \\
    FWI                      & .572 & .483 & .473 & .435 & .454 & .241 & .172 & .084 \\
    FWI System components    & .568 & .522 & .499 & .408 & .478 & .273 & .128 & .255 \\
    Logistic regression      & .701 & .660 & .636 & .537 & .863 & .656 & .444 & .337 \\
    Gradient boosting        & .710 & .656 & .573 & .516 & .919 & .739 & .653 & .483 \\
    Gradient boosting, \datasetPrev{} samples & .709 & .640 & .583 & .529 & .904 & .781 & .692 & .572 \\
    Lasso, person-period     & .705 & .655 & .618 & .511 & .833 & .651 & .483 & .349 \\
    GAM, person-period       & .712 & .663 & .618 & .546 & .703 & .604 & .493 & .309 \\
    Cox                      & .704 & .649 & .630 & .520 & .836 & .662 & .448 & .357 \\
    Weibull                  & .700 & .648 & .635 & .521 & .844 & .666 & .442 & .358 \\
    IPCW boosting            & .709 & .690 & .584 & .500 & .915 & .693 & .645 & .511 \\
    XGBoost AFT              & .725 & .689 & .644 & .598 & .789 & .549 & .430 & .189 \\
    Hawkes                   & .731 & .686 & .603 & .519 & .930 & .727 & .650 & .546 \\
    Linear spread            & .731 & .692 & .601 & .495 & .927 & .727 & .631 & .561 \\
    PyTorchFire              & .741 & .697 & .651 & .655 & .828 & .443 & .314 & .161 \\
    Neural-param.\ CA        & .742 & .703 & .659 & .636 & .829 & .442 & .304 & .178 \\
    \survmodel{}$^\ast$      & .737 & .693 & .591 & .534 & .900 & .642 & .705 & .596 \\
    \survmodel{}             & .733 & .696 & .650 & .541 & .912 & .681 & .530 & .533 \\
    \neuralmodel{}$^\ast$    & .739 & .696 & .594 & .522 & .903 & .716 & .684 & .590 \\
    \neuralmodel{}           & .730 & .678 & .598 & .553 & .924 & .731 & .662 & .496 \\
    \bottomrule
  \end{tabular}
  \caption{FireMPC protocol, all models: precision and recall at the threshold 0.5, same rows and conventions as \cref{tab:supp_firempc_a}.}
  \label{tab:supp_firempc_b}
\end{table*}

\paragraph{All Models on \dataset{}.}
\Cref{tab:supp_firempc_eu} extends the \dataset{} rows of \cref*{tab:firempc} of the main paper by the models trained on the FireMPC-style samples and the two reference scores.
\looseness=1 The validation samples of \dataset{} contain fewer positives than the test samples (0.091 against 0.130), so after isotonic regression almost no patch exceeds the threshold of 0.5 at $\Delta t\ge7$, and we report F1 at $\Delta t=1$ only.
The climatology uses the historical fire frequency at the location of the patch, whereas \survmodel{} and \neuralmodel{} receive no coordinates of the patch.
On \dataset{}, the Brier score of \neuralmodel{} after isotonic regression is 0.062, 0.091, 0.095 and 0.097 at $\Delta t=1$, 7, 15 and 30, below the lowest value of the five baselines in \cref*{tab:firempc} of the main paper, which is 0.068 for PyTorchFire at $\Delta t=1$ and 0.093, 0.098 and 0.099 for gradient boosting at $\Delta t=7$, 15 and 30.

\begin{table}[t]
  \centering
  \footnotesize
  \setlength{\tabcolsep}{3.2pt}
  \begin{tabular}{@{}l ccccc c@{}}
    \toprule
    & \multicolumn{5}{c}{PR-AUC$\uparrow$ at $\Delta t$} & F1$\uparrow$ \\
    \cmidrule(lr){2-6} \cmidrule(lr){7-7}
    Model & 1 & 7 & 15 & 30 & Mean & $\Delta t=1$ \\
    \midrule
    \multicolumn{7}{@{}l}{\emph{Trained on the \dataset{} samples}} \\
    3D U-Net (ours)          & .589 & \textbf{.542} & \textbf{.546} & \textbf{.537} & \textbf{.554} & -- \\
    \survmodel{}$^\ast$      & .629 & .524 & .466 & .423 & .511 & .354 \\ %
    \neuralmodel{}$^\ast$    & .707 & .483 & .393 & .350 & .483 & .642 \\ %
    \midrule
    \multicolumn{7}{@{}l}{\emph{Reference scores}} \\
    Persistence              & .628 & .323 & .215 & .155 & .330 & -- \\
    Climatology              & .440 & .440 & .440 & .440 & .440 & -- \\
    \midrule
    \multicolumn{7}{@{}l}{\emph{Trained on landmarks of the datacube}} \\
    FWI                      & .369 & .337 & .344 & .274 & .331 & .000 \\
    Gradient boosting        & .559 & .408 & .354 & .325 & .412 & .306 \\
    IPCW boosting            & .523 & .381 & .257 & .253 & .354 & .078 \\
    PyTorchFire$^\ddagger$   & .592 & .324 & .180 & .145 & .310 & .589 \\
    Neural-param.\ CA$^\ddagger$ & .594 & .293 & .159 & .139 & .296 & .607 \\
    \survmodel{}             & .684 & .445 & .361 & .312 & .451 & .522 \\
    \neuralmodel{}           & \textbf{.724} & .465 & .391 & .363 & .486 & \textbf{.649} \\ %
    \bottomrule
  \end{tabular}
  \caption{FireMPC protocol on \dataset{}, all models: 15{,}000 FireMPC-style test samples of 2023--2025, conventions as in \cref*{tab:firempc} of the main paper.
  $^\ast$: trained only on the 4{,}347 FireMPC-style training samples of \dataset{}.
  $^\ddagger$: parameters calibrated and networks trained on \datasetPrev{}.
  Bold: best value per column. --: not applicable to the reference scores or not evaluated.}
  \label{tab:supp_firempc_eu}
\end{table}

\Cref{supp:results:selection} relates the long-$\Delta t$ lead of the U-Net to the selection of the FireMPC-style samples, and the lead reverses in favor of \survmodel{} and \neuralmodel{} on the cumulative event (\cref{tab:supp_cum}).

\paragraph{Target-Matched Comparison.}\looseness=1 The label of the FireMPC protocol is fire in the patch on the target day, whereas \survmodel{} and \neuralmodel{} score the first fire after the landmark up to the target day, $F_\mathcal{P}(\Delta t+1)$.
To compare all models on the same event, we label each test sample with fire in the patch on any day after the input window up to the target day, which raises the share of positive test samples from 0.23 to 0.31, 0.33, 0.34 and 0.36 at $\Delta t=1$, 7, 15 and 30, and retrain the U-Net on these labels with three seeds and the hyperparameters of \cref{supp:baselines}.
\survmodel{} leads the U-Net on this event by 0.111 to 0.129 and \neuralmodel{}, with one seed, by 0.104 to 0.132 at every $\Delta t$ (\cref{tab:supp_cum}).
On \dataset{}, the cumulative event raises the share of positive test samples from 0.13 to between 0.34 and 0.37.
On this event, \survmodel{} leads the retrained U-Net by 0.069 to 0.110 and \neuralmodel{} by 0.068 to 0.111 at every $\Delta t$.

\begin{table}[t]
  \centering
  \footnotesize
  \setlength{\tabcolsep}{4pt}
  \begin{tabular}{@{}lcccc@{}}
    \toprule
    & \multicolumn{4}{c}{PR-AUC$\uparrow$ at $\Delta t$} \\
    \cmidrule(lr){2-5}
    Model & 1 & 7 & 15 & 30 \\
    \midrule
    \multicolumn{5}{@{}l}{\emph{\datasetPrev{}, temporal split}} \\
    3D U-Net, retrained on the cumulative event & .852 & .786 & .752 & .693 \\
    \survmodel{}                                & .971 & .915 & \textbf{.866} & \textbf{.804} \\
    \neuralmodel{}$^\S$                    & \textbf{.972} & \textbf{.918} & \textbf{.866} & .797 \\
    \midrule
    \multicolumn{5}{@{}l}{\emph{\dataset{}, temporal split}} \\
    3D U-Net, retrained on the cumulative event & .818 & .823 & .820 & .799 \\
    \survmodel{}                                & .928 & \textbf{.897} & \textbf{.889} & .875 \\
    \neuralmodel{}                              & \textbf{.929} & .893 & .888 & \textbf{.877} \\
    \bottomrule
  \end{tabular}
  \caption{FireMPC-style test samples labeled with fire in the patch on any day after the input window up to the target day, means over three seeds, no weather after the landmark. Bold: best value per column within each block. $^\S$One seed.}
  \label{tab:supp_cum}
\end{table}

\begin{table}[!tb]
  \centering
  \footnotesize
  \setlength{\tabcolsep}{3.6pt}
  \begin{tabular}{@{}lcccccc@{}}
    \toprule
    & \multicolumn{2}{c}{Temporal} & \multicolumn{2}{c}{Block} & \multicolumn{2}{c}{Random} \\
    \cmidrule(lr){2-3} \cmidrule(lr){4-5} \cmidrule(lr){6-7}
    Variant & 1 & 30 & 1 & 30 & 1 & 30 \\
    \midrule
    \survmodel{}                            & .778 & .543 & .792 & .631 & .774 & .604 \\
    \midrule
    \multicolumn{7}{@{}l}{\emph{Head (encoder of \survmodel{})}} \\
    Bernstein~\cite{campanella2025flexible} & .770 & .542 & .781 & .624 & .770 & .587 \\
    Cox~\cite{katzman2018deepsurv}          & .762 & .544 & .785 & .630 & .766 & .600 \\
    DeepHit~\cite{lee2018deephit}           & .777 & .545 & .793 & .648 & .775 & .614 \\
    Sigmoid per horizon$^\P$              & .773 & .536 & .795 & .618 & -- & -- \\
    \midrule
    \multicolumn{7}{@{}l}{\emph{Encoder (logistic-hazard head)}} \\
    Joint attention                         & .771 & .536 & .791 & .623 & -- & -- \\
    Local temporal attention                & .776 & .538 & -- & -- & -- & -- \\
    3D stem                                 & .775 & .548 & .792 & .631 & -- & -- \\
    Width $d=128$                           & .776 & .536 & -- & -- & -- & -- \\
    U-TAE~\cite{garnot2021panoptic}         & .774 & .545 & -- & -- & -- & -- \\
    ConvLSTM~\cite{shi2015convolutional}    & .764 & .538 & -- & -- & -- & -- \\
    \midrule
    \multicolumn{7}{@{}l}{\emph{Hazard coupling (encoder of \survmodel{})}} \\
    Free kernel                             & .774 & .541 & .797 & .627 & .766 & .586 \\
    RD kernel                               & .772 & .530 & .791 & .620 & .763 & .540 \\
    RD kernel + correction                  & .771 & .537 & .797 & .632 & .769 & .589 \\
    Learned kernel in km                    & .772 & .535 & .797 & .625 & .768 & .589 \\
    Fourier kernel (\neuralmodel{})         & .776 & .540 & .799 & .622 & .766 & .591 \\
    Standalone FNO~\cite{li2021fourier}     & .763 & .545 & .790 & .641 & .757 & .557 \\
    \bottomrule
  \end{tabular}
  \caption{Architectures on three splits: PR-AUC$\uparrow$ under the FireMPC protocol at $\Delta t=1$ and 30, without weather after the landmark, means over three seeds.
  Values are comparable only within a split.
  $^\P$: no survival curve, $F_\mathcal{P}(\tau)$ decreases between two horizons for 20.8\,\% of the random test landmarks of the temporal split.
  --: not run.
  All $\Delta t$, C$^{td}$ and IBS on the temporal split: \cref{tab:supp_ablation_heads}.}
  \label{tab:arch}
\end{table}

\subsection{Sample Selection of the FireMPC Protocol}
\label{supp:results:selection}
In the released \datasetPrev{} samples, the positives show fire on the last stored day and the negatives do not, and we take fire on the following day as the target (\cref{supp:setup}).
Of the positive test samples, 70\,\%, 73\,\%, 67\,\% and 38\,\% still burn on the target day on the temporal, block and random split and on \dataset{}, against at most 0.5\,\% of the negative samples.
The selection label alone, which lies after the input window and is not available to any model, therefore reaches a PR-AUC of 0.70, 0.73, 0.67 and 0.38 on the four test sets.
A model trained on these samples can learn which locations and seasons yield positives independently of $\Delta t$, because the same positive and negative samples serve all four $\Delta t$ and only their input windows shift.
On the temporal split, the test years lie after the training years, and the reimplemented U-Net falls from 0.669 at $\Delta t=1$ to 0.489 at $\Delta t=30$.
On the block and random split and on \dataset{}, its PR-AUC falls less with $\Delta t$ (from 0.779 to 0.654, 0.749 to 0.698 and 0.589 to 0.537).
On \dataset{}, the climatology, which uses the historical fire frequency at the location of the patch, reaches a PR-AUC of 0.440 at every $\Delta t$, above \survmodel{} from $\Delta t=15$ on.

\subsection{Neural Operators and Seed Ranges}
\label{supp:results:no}
\Cref{tab:supp_no} extends \cref*{tab:no} of the main paper by the operator models trained only on the \datasetPrev{} samples.
Over the three seeds of the temporal split, the patch PR-AUC of \neuralmodel{} spans 0.773--0.779, 0.695--0.701, 0.619--0.622 and 0.537--0.544 at $\Delta t=1$, 7, 15 and 30, and that of \survmodel{} 0.775--0.782, 0.672--0.686, 0.606--0.615 and 0.541--0.545, so every seed of \neuralmodel{} exceeds every seed of \survmodel{} at $\Delta t=7$ and 15.
The models trained only on the \datasetPrev{} samples, when they train with weather, receive it with probability 0.5 (weather dropout).

\paragraph{Bootstrap Intervals and Test Years.}
\Cref{tab:supp_boot} gives 95\,\% bootstrap intervals of the PR-AUC under the FireMPC protocol on the temporal split.
We resample the 15{,}000 test samples 1{,}000 times with replacement, compute the seed mean of the PR-AUC of each model on every resample and take the 2.5th and 97.5th percentiles, and we treat the differences between two models on the same resamples in the same way.
The resampling treats the test samples as independent, although samples of the same fire are correlated.
The intervals of \survmodel{} and \neuralmodel{} against the U-Net exclude zero at every $\Delta t$, with lower ends of at least 0.036.
The lead of \neuralmodel{} over \survmodel{} at $\Delta t=7$ and 15 has the intervals 0.010 to 0.024 and 0.004 to 0.016, and its lead in the mean over the four $\Delta t$ has the interval 0.001 to 0.010.
\Cref{tab:supp_years} splits the test samples by year. The record season 2023 holds 6{,}066 of them with 32.6\,\% positives, against 18.6\,\% in 2024 and 15.6\,\% in 2025.
\survmodel{} and \neuralmodel{} exceed the U-Net in every year at every $\Delta t$, by 0.009 to 0.080 in 2023 and by 0.057 to 0.178 in 2024 and 2025, and \neuralmodel{} exceeds \survmodel{} at $\Delta t=7$ and 15 in all three years.

\begin{table}[!b]
  \centering
  \footnotesize
  \setlength{\tabcolsep}{4pt}
  \begin{tabular}{@{}llcccc@{}}
    \toprule
    & & \multicolumn{4}{c}{PR-AUC$\uparrow$ at $\Delta t$} \\
    \cmidrule(lr){3-6}
    Year & Model & 1 & 7 & 15 & 30 \\
    \midrule
    2023 & 3D U-Net (ours) & .699 & .645 & .622 & .566 \\
         & \survmodel{}    & .779 & .696 & .631 & .583 \\
         & \neuralmodel{}  & .773 & .707 & .635 & .576 \\
    \midrule
    2024 & 3D U-Net (ours) & .633 & .554 & .512 & .484 \\
         & \survmodel{}    & .772 & .695 & .643 & .546 \\
         & \neuralmodel{}  & .758 & .724 & .660 & .541 \\
    \midrule
    2025 & 3D U-Net (ours) & .631 & .472 & .432 & .342 \\
         & \survmodel{}    & .787 & .626 & .549 & .452 \\
         & \neuralmodel{}  & .809 & .645 & .561 & .468 \\
    \bottomrule
  \end{tabular}
  \caption{PR-AUC under the FireMPC protocol per test year of the temporal split, means over three seeds, no weather after the landmark. The years hold 6{,}066, 4{,}703 and 4{,}231 test samples with 32.6\,\%, 18.6\,\% and 15.6\,\% positives.}
  \label{tab:supp_years}
\end{table}

\begin{table*}[!t]
  \centering
  \footnotesize
  \setlength{\tabcolsep}{3.4pt}
  \begin{tabular}{@{}l c cccc cccc@{}}
    \toprule
    & & \multicolumn{4}{c}{No weather after the landmark} & \multicolumn{4}{c}{GEFSv12 forecast} \\
    \cmidrule(lr){3-6} \cmidrule(lr){7-10}
    Model & Seeds & 1 & 7 & 15 & 30 & 1 & 7 & 15 & 30 \\
    \midrule
    \multicolumn{10}{@{}l}{\emph{Trained on the landmarks of the datacube}} \\
    \survmodel{}                    & 3 & .778 & .680 & .611 & .543 & .786 & .690 & .617 & .547 \\
    FNO, cross-entropy              & 3 & .760 & .697 & .625 & .551 & -- & -- & -- & -- \\
    FNO, survival                   & 3 & .763 & .692 & .622 & .545 & .780 & .706 & .628 & .552 \\
    \neuralmodel{}                  & 3 & .776 & .698 & .621 & .540 & .807 & .699 & .619 & .545 \\
    \midrule
    \multicolumn{10}{@{}l}{\emph{Trained only on the \datasetPrev{} samples}} \\
    \survmodel{}$^\ast$             & 3 & .764 & .684 & .621 & .539 & .757 & .690 & .617 & .531 \\
    FNO, survival$^\ast$            & 3 & .757 & .687 & .622 & .552 & .774 & .695 & .627 & .551 \\
    \neuralmodel{}$^\ast$           & 3 & .775 & .700 & .625 & .533 & .782 & .703 & .625 & .541 \\
    \bottomrule
  \end{tabular}
  \caption{Neural operators under the FireMPC protocol on the temporal split: PR-AUC$\uparrow$ at $\Delta t\in\{1,7,15,30\}$.
  No weather: models trained and evaluated without weather after the landmark.
  $^\ast$: trained only on the \datasetPrev{} training samples, with weather dropout (probability 0.5) in the GEFSv12 columns.
  --: not trained with the forecast.}
  \label{tab:supp_no}
\end{table*}

\begin{table*}[!t]
  \centering
  \footnotesize
  \setlength{\tabcolsep}{3.4pt}
  \begin{tabular}{@{}ll cccc cccc@{}}
    \toprule
    & & \multicolumn{4}{c}{No weather after the landmark} & \multicolumn{4}{c}{GEFSv12 forecast} \\
    \cmidrule(lr){3-6} \cmidrule(lr){7-10}
    Split & Model & 1 & 7 & 15 & 30 & 1 & 7 & 15 & 30 \\
    \midrule
    Temporal & \survmodel{}    & .778 & .680 & .611 & .543 & .786 & .690 & .617 & .547 \\
             & FNO, survival   & .763 & .692 & .622 & .545 & .780 & .706 & .628 & .552 \\
             & \neuralmodel{}  & .776 & .698 & .621 & .540 & .807 & .699 & .619 & .545 \\
    \midrule
    Block    & \survmodel{}    & .792 & .740 & .702 & .631 & .814 & .748 & .710 & .632 \\
             & FNO, survival   & .790 & .750 & .696 & .641 & .799 & .761 & .701 & .636 \\
             & \neuralmodel{}  & .799 & .752 & .696 & .622 & .820 & .759 & .702 & .634 \\
    \midrule
    Random   & \survmodel{}    & .774 & .712 & .676 & .604 & .769 & .706 & .653 & .577 \\
             & FNO, survival   & .757 & .699 & .652 & .557 & .764 & .704 & .643 & .542 \\
             & \neuralmodel{}  & .766 & .709 & .667 & .591 & .790 & .713 & .662 & .584 \\
    \midrule
    Europe   & \survmodel{}    & .684 & .445 & .361 & .312 & .668 & .491 & .390 & .317 \\
             & FNO, survival   & .705 & .483 & .371 & .334 & .720 & .498 & .409 & .344 \\
             & \neuralmodel{}  & .724 & .465 & .391 & .363 & .731 & .489 & .391 & .343 \\
    \bottomrule
  \end{tabular}
  \caption{Weather forecast on all splits under the FireMPC protocol: PR-AUC$\uparrow$, means over three seeds.
  GEFSv12: trained with up to 30 days of weather after the landmark, evaluated with the GEFSv12 forecast. Test days before 2021 keep the weather of the landmark day.}
  \label{tab:supp_weather}
\end{table*}

\begin{table*}[!t]
  \centering
  \footnotesize
  \setlength{\tabcolsep}{2.6pt}
  \begin{tabular}{@{}l ccccc@{}}
    \toprule
    & \multicolumn{4}{c}{PR-AUC at $\Delta t$} & \\
    \cmidrule(lr){2-5}
    & 1 & 7 & 15 & 30 & Mean \\
    \midrule
    3D U-Net (ours)   & .669 [.653, .684] & .589 [.572, .606] & .554 [.538, .571] & .489 [.474, .507] & .575 [.561, .590] \\
    \survmodel{}      & .778 [.763, .794] & .680 [.664, .697] & .611 [.594, .628] & .543 [.527, .561] & .653 [.640, .668] \\
    \neuralmodel{}    & .776 [.760, .792] & .698 [.682, .714] & .621 [.604, .639] & .540 [.524, .558] & .659 [.646, .672] \\
    \midrule
    \survmodel{} $-$ U-Net             & $+.110$ [$+.097$, $+.123$] & $+.091$ [$+.076$, $+.107$] & $+.057$ [$+.043$, $+.070$] & $+.054$ [$+.039$, $+.068$] & $+.078$ [$+.068$, $+.088$] \\
    \neuralmodel{} $-$ U-Net           & $+.107$ [$+.093$, $+.122$] & $+.109$ [$+.092$, $+.124$] & $+.067$ [$+.053$, $+.080$] & $+.051$ [$+.036$, $+.066$] & $+.084$ [$+.074$, $+.093$] \\
    \neuralmodel{} $-$ \survmodel{}    & $-.003$ [$-.010$, $+.005$] & $+.018$ [$+.010$, $+.024$] & $+.010$ [$+.004$, $+.016$] & $-.002$ [$-.008$, $+.004$] & $+.006$ [$+.001$, $+.010$] \\
    \bottomrule
  \end{tabular}
  \caption{PR-AUC under the FireMPC protocol on the temporal split with 95\,\% bootstrap intervals over the 15{,}000 test samples (1{,}000 resamples, seed means, no weather after the landmark). Lower block: paired differences on the same resamples, computed before rounding.}
  \label{tab:supp_boot}
\end{table*}

\begin{table*}[!t]
  \centering
  \footnotesize
  \setlength{\tabcolsep}{3.0pt}
  \begin{tabular}{@{}l cccc cccc cccc cccc@{}}
    \toprule
    & \multicolumn{4}{c}{Temporal} & \multicolumn{4}{c}{Block} & \multicolumn{4}{c}{Random} & \multicolumn{4}{c}{Europe} \\
    \cmidrule(lr){2-5} \cmidrule(lr){6-9} \cmidrule(lr){10-13} \cmidrule(lr){14-17}
    Model & 1 & 7 & 15 & 30 & 1 & 7 & 15 & 30 & 1 & 7 & 15 & 30 & 1 & 7 & 15 & 30 \\
    \midrule
    \multicolumn{17}{@{}l}{\emph{Reported in~\cite{mpcfire2025}}} \\
    3D U-Net$^\dagger$        & .678 & -- & -- & -- & -- & -- & -- & -- & -- & -- & -- & -- & -- & -- & -- & -- \\
    Best of 13 networks$^\dagger$ & .678 & -- & -- & -- & -- & -- & -- & -- & -- & -- & -- & -- & -- & -- & -- & -- \\
    \midrule
    \multicolumn{17}{@{}l}{\emph{No weather after the landmark}} \\
    Persistence               & .734 & .614 & .496 & .373 & .763 & .648 & .542 & .399 & .727 & .590 & .462 & .324 & .628 & .323 & .215 & .155 \\
    Climatology               & .350 & .350 & .350 & .350 & .521 & .521 & .521 & .521 & .421 & .421 & .421 & .421 & .440 & .440 & .440 & .440 \\
    LR on window fire         & .756 & .627 & .505 & .383 & .773 & .655 & .562 & .403 & .745 & .605 & .486 & .337 & .683 & .379 & .245 & .159 \\
    3D U-Net (ours)           & .669 & .589 & .554 & .489 & .779 & .705 & .648 & .654 & .749 & .729 & .715 & .698 & .589 & .542 & .546 & .537 \\
    3D U-Net, landmarks       & -- & -- & -- & -- & -- & -- & -- & -- & .766 & .708 & .650 & .555 & -- & -- & -- & -- \\
    \survmodel{}$^\ast$       & .764 & .684 & .621 & .539 & .786 & .753 & .712 & .643 & .797 & .737 & .732 & .668 & .629 & .524 & .466 & .423 \\
    \survmodel{}              & .778 & .680 & .611 & .543 & .792 & .740 & .702 & .631 & .774 & .712 & .676 & .604 & .684 & .445 & .361 & .312 \\
    \neuralmodel{}            & .776 & .698 & .621 & .540 & .799 & .752 & .696 & .622 & .766 & .709 & .667 & .591 & .724 & .465 & .391 & .363 \\
    \neuralmodel{} w/o survival & .771 & .694 & .614 & .539 & .790 & .757 & .689 & .627 & .761 & .709 & .655 & .570 & -- & -- & -- & -- \\
    \midrule
    \multicolumn{17}{@{}l}{\emph{GEFSv12 forecast}} \\
    \survmodel{}              & .786 & .690 & .617 & .547 & .814 & .748 & .710 & .632 & .769 & .706 & .653 & .577 & .668 & .491 & .390 & .317 \\
    \neuralmodel{}            & .807 & .699 & .619 & .545 & .820 & .759 & .702 & .634 & .790 & .713 & .662 & .584 & .731 & .489 & .391 & .343 \\
    \neuralmodel{} w/o survival & .776 & .698 & .619 & .542 & .797 & .760 & .692 & .636 & .768 & .710 & .653 & .563 & -- & -- & -- & -- \\
    \bottomrule
  \end{tabular}
  \caption{FireMPC protocol, all models on all splits: PR-AUC$\uparrow$ at $\Delta t\in\{1,7,15,30\}$, conventions as in \cref*{tab:main} of the main paper.
  3D U-Net, landmarks: trained on the same landmarks as \survmodel{} instead of the FireMPC-style samples.
  \survmodel{}$^\ast$: trained only on the FireMPC-style samples of the split.
  \neuralmodel{} w/o survival: trained with binary cross-entropy instead of the survival likelihood. 
  Means over three seeds. $^\dagger$: reported at $\Delta t=1$ only~\cite{mpcfire2025}. --: not reported or not run.}
  \label{tab:supp_main}
\end{table*}

\subsection{Weather Forecast on All Splits}
\label{supp:results:weather}
\Cref{tab:supp_weather} repeats the weather comparison of \cref*{tab:no} of the main paper for \survmodel{}, the standalone FNO and \neuralmodel{} on all splits.
Test days before 2021 have no GEFSv12 forecast in our data and keep the weather of the landmark day (\cref*{sec:setup} of the main paper).
With the forecast, \neuralmodel{} exceeds \survmodel{} at $\Delta t=1$ on the temporal, block and random split by 0.021, 0.006 and 0.021.
On \dataset{}, whose test years 2023--2025 the forecast covers, it raises the PR-AUC of \survmodel{} at $\Delta t=7$ and 15 by 0.046 and 0.029 and that of \neuralmodel{} at $\Delta t=1$ and 7 by 0.007 and 0.024.

\subsection{All Models on All Splits}
\label{supp:results:main}
\Cref{tab:supp_main} extends \cref*{tab:main} of the main paper by the networks reported in~\cite{mpcfire2025}, \neuralmodel{} without the survival likelihood and two training controls.
The U-Net trained on the landmarks of the random split, like \survmodel{}, reaches a PR-AUC of 0.766, 0.708, 0.650 and 0.555 as a mean over three seeds and lies below \survmodel{} at every $\Delta t$.
With the GEFSv12 forecast, \neuralmodel{} without the survival likelihood falls below \neuralmodel{} at $\Delta t=1$ on all three Canadian splits, by 0.022 to 0.031.

\begin{table*}[!t]
  \centering
  \footnotesize
  \setlength{\tabcolsep}{3.2pt}
  \begin{tabular}{@{}l c cc cc cc cc cc cc cc@{}}
    \toprule
    & & \multicolumn{2}{c}{AP$\uparrow$} & \multicolumn{2}{c}{$|\log$ area$|\downarrow$} & \multicolumn{2}{c}{$\rho$ area$\uparrow$} & \multicolumn{2}{c}{IoU$\uparrow$} & \multicolumn{2}{c}{F1$_{5\,\mathrm{km}}\uparrow$} & \multicolumn{2}{c}{F1$_{10\,\mathrm{km}}\uparrow$} & \multicolumn{2}{c}{FSS$_{5\times5}\uparrow$} \\
    \cmidrule(lr){3-4} \cmidrule(lr){5-6} \cmidrule(lr){7-8} \cmidrule(lr){9-10} \cmidrule(lr){11-12} \cmidrule(lr){13-14} \cmidrule(lr){15-16}
    Model & Seeds & 7 & 30 & 7 & 30 & 7 & 30 & 7 & 30 & 7 & 30 & 7 & 30 & 7 & 30 \\
    \midrule
    Distance buffer                 & -- & .241 & .314 & .87 & 1.21 & .39 & .36 & .179 & .197 & .430 & .464 & .564 & .563 & .437 & .442 \\
    \survmodel{}, per cell          & 3 & .288 & .317 & 3.83 & 5.33 & $-.17$ & .04 & .174 & .159 & .438 & .411 & .560 & .527 & .187 & .177 \\
    3D U-Net, per patch             & 3 & .069 & .146 & 3.62 & 2.39 & -- & -- & -- & -- & -- & -- & -- & -- & -- & -- \\
    FNO, survival, per patch        & 3 & .296 & .342 & 3.21 & 1.96 & .09 & .42 & -- & -- & -- & -- & -- & -- & -- & -- \\
    \neuralmodel{}, no weather      & 3 & .321 & .329 & .85 & .53 & .49 & .61 & .179 & .198 & .430 & .457 & .530 & .559 & .452 & .481 \\
    \neuralmodel{}, GEFSv12         & 3 & .324 & .349 & .72 & .67 & .61 & .55 & .190 & .208 & .451 & .478 & .563 & .583 & .471 & .420 \\
    \bottomrule
  \end{tabular}
  \caption{Fire maps, all metrics, for the 60 test fire complexes with the largest growth (\cref*{sec:results:firemap} of the main paper), new fire within 7 and 30 days after the landmark.
  IoU and F1 use the map at the threshold chosen on validation fires, F1 with a tolerance of one or two cells.
  3D U-Net: reimplemented FireMPC baseline, one network per $\Delta t$, scored on the patch centered on each cell, curve interpolated between its four networks ($\Delta t=1$, 7, 15 and 30).
  FNO: standalone survival FNO without weather after the landmark, scored on the patch around each cell.
  Rows with three seeds pool the Monte Carlo paths (\neuralmodel{}) or average the probabilities (\survmodel{}) of the seeds. AP: average precision of new fire cells. $|\log$ area$|$: mean absolute log ratio of predicted and observed new area. $\rho$: rank correlation of the new area over the complexes. FSS: fractions skill score with a $5\times5$ window. --: not evaluated.}
  \label{tab:supp_firemap}
\end{table*}

\subsection{Architectures Across Splits}
\label{supp:results:arch}
\Cref{tab:arch} changes one component of \survmodel{} at a time, keeps the training protocol of \cref*{sec:setup} of the main paper and repeats the configurations on the temporal, block and random split without weather after the landmark.
The first block replaces the logistic-hazard head with a Bernstein transformation model~\cite{campanella2025flexible}, a Cox proportional-hazards head~\cite{katzman2018deepsurv}, DeepHit~\cite{lee2018deephit} or independent sigmoid outputs at seven horizons trained with binary cross-entropy.
The second block keeps the logistic-hazard head and replaces the encoder by joint attention over all $30\times169$ tokens, temporal attention over the 30 days of the $3\times3$ neighborhood, a 3D convolutional stem over $3\times3$ pixels and 3 days, a width of $d=128$, the U-Net with temporal attention encoder (U-TAE)~\cite{garnot2021panoptic} or ConvLSTM~\cite{shi2015convolutional}.
The third block couples the hazards of neighboring pixels (\cref*{sec:method:rd} of the main paper) with a free kernel over the $11\times11$ neighborhood, the reaction--diffusion (RD) kernel, the RD kernel with a learned correction, a learned kernel over offsets in kilometers or the Fourier kernel of \neuralmodel{}, and adds the standalone FNO~\cite{li2021fourier}.
The RD kernel is the one-day Green's function of advection and diffusion, a Gaussian whose shift and width follow the spread rates of the Canadian Forest Fire Behavior Prediction System, followed by a saturating response to the summed contact.
The correction multiplies this Green's function by $\exp(\psi_\theta)$ with a one-layer MLP $\psi_\theta$ over the offset in kilometers, the local weather and the fuel type, and the learned kernel in kilometers applies the same MLP to an isotropic Gaussian.
On all three splits, every head lies within 0.017 of the logistic hazard at $\Delta t=1$ and 30.
On the temporal split, the seven encoders lie within 0.014 of each other in PR-AUC at every $\Delta t$, and the seed standard deviation of their PR-AUC reaches 0.008.
Joint attention, which attends to $25.7$\,M instead of $1.0$\,M token pairs per block (\cref*{sec:method:backbone} of the main paper), changes the PR-AUC by $-0.007$ to $+0.001$.
With the logistic-hazard head, U-TAE and ConvLSTM also exceed the reimplemented 3D U-Net at every $\Delta t$ (\eg 0.545 and 0.538 against 0.489 at $\Delta t=30$), so the margin in \cref*{tab:firempc} of the main paper does not depend on the transformer encoder.
Without weather after the landmark, the FNO and \neuralmodel{} lead \survmodel{} at $\Delta t=7$ on the temporal and the block split by 0.010 to 0.018 (\cref{tab:supp_weather}).

\begin{figure*}[!tb]
  \centering
  \includegraphics[width=\linewidth]{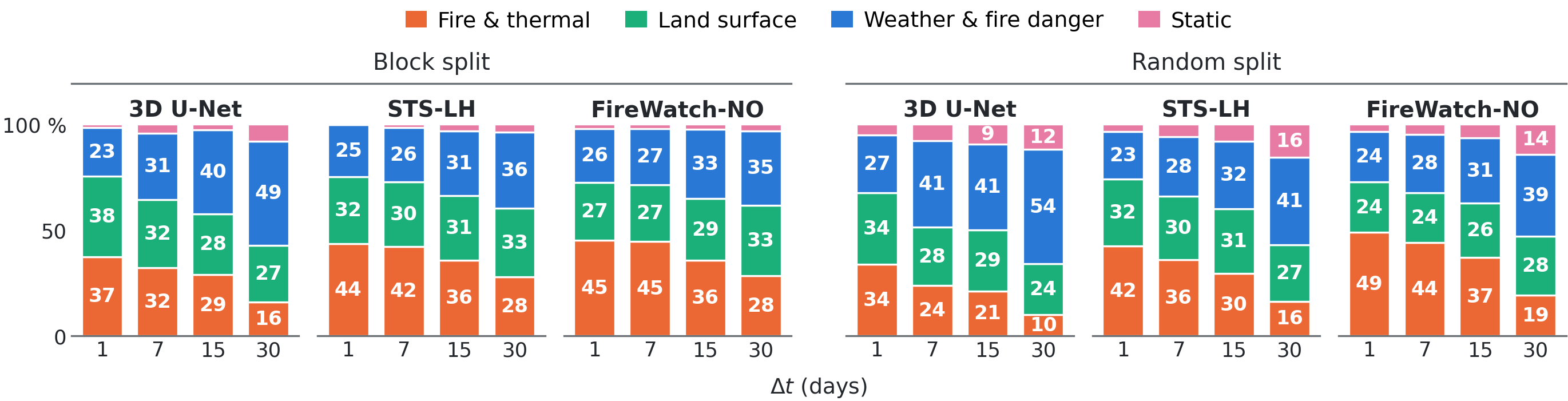}
  \caption{Share of each input group in the Shapley values as in \cref*{fig:shapley} of the main paper, on the block (left) and the random split (right).
  Negative group values (no lower than $-0.013$) count as zero, and the panels omit shares below 9\,\%.}
  \label{fig:supp_shapley}
\end{figure*}

\begin{figure*}[!tb]
  \centering
  \includegraphics[width=\linewidth]{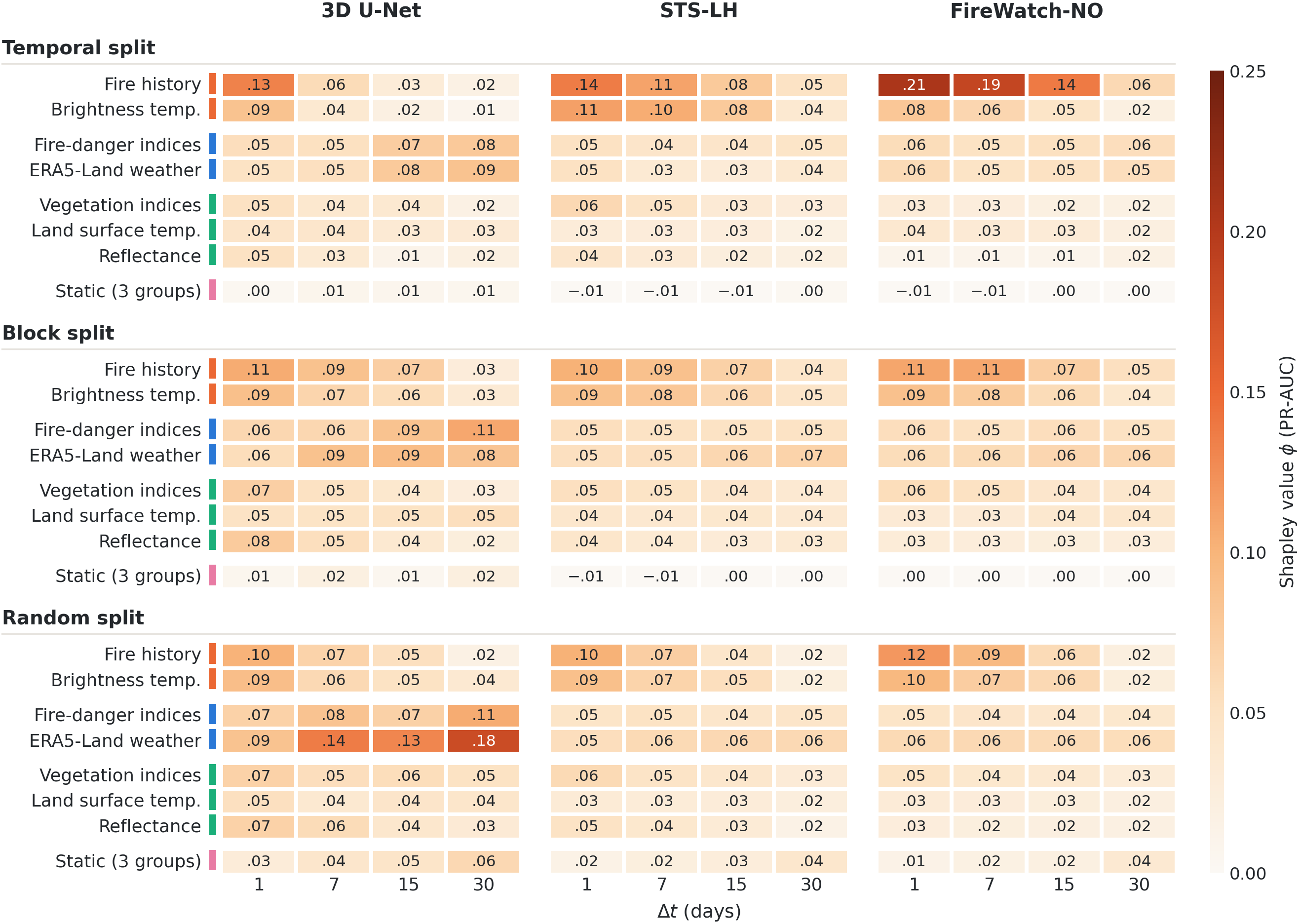}
  \caption{Exact group Shapley values $\phi$ of the patch PR-AUC per input group on the temporal, block and random split, with one color scale for all panels.
  The color marks assign the groups to the four categories of \cref{fig:supp_shapley}. Static: infrastructure, terrain and land cover combined.}
  \label{fig:supp_shapley_groups}
\end{figure*}

\subsection{All Fire-Map Metrics}
\label{supp:results:firemap}
\Cref{tab:supp_firemap} reports all metrics of the maps of \cref*{sec:results:firemap} of the main paper.
A fire complex is a connected component of the cells with fire on one of the last three input days, after a dilation by three cells, that holds at least 15 fire cells.
Its region is the bounding box of the component with a margin of 20 cells, at most 112 cells per side, and candidate landmarks lie three days apart.
Among the candidates with at least 50 new fire cells within 30 days, we take the 60 of the test years with the most new fire cells that do not overlap an earlier choice within 25 days, and 14 of the validation years in the same way.
The maps of \neuralmodel{} pool the 100 Monte Carlo paths of each of the three seeds and give each cell the share of the 300 paths of the coupled hazards that reach it, and \survmodel{}, per cell, scores each cell by the center-pixel curve of the patch centered on it, averaged over its three seeds.
For the single seeds of \neuralmodel{} with 100 paths each, the area error stays between 0.55 and 0.92 and the rank correlation $\rho$ between 0.45 and 0.62.
The distance buffer scores each cell by $1/(1+d)$, where $d$ is the Euclidean distance in cells to the nearest cell with fire on one of the last three input days, and its map holds the cells with $d\le r$, with the radius $r$ of 1 cell for 7 days and 2 cells for 30 days chosen by the mean IoU on the 14 validation complexes.
Without weather, \neuralmodel{} and the distance buffer reach a similar IoU (0.179 and 0.198 against 0.179 and 0.197) and a similar F1 with a tolerance of one cell (0.430 and 0.457 against 0.430 and 0.464) at 7 and 30 days, whereas the AP of \neuralmodel{} is higher (0.321 and 0.329 against 0.241 and 0.314) and its area error is lower (0.85 and 0.53 against 0.87 and 1.21).
With the GEFSv12 forecast, the IoU of \neuralmodel{} exceeds that of the buffer by 0.011 at 7 and 30 days and its F1 with a tolerance of one cell by 0.021 and 0.014.
\survmodel{} predicts less new area than observed for 98 and 100\,\% of the complexes at 7 and 30 days and the U-Net predicts more for 97 and 98\,\%.

\subsection{Input Importance on All Splits}
\label{supp:results:shap}
\Cref{fig:supp_shapley} repeats \cref*{fig:shapley} of the main paper for the block and the random split (5{,}222 test samples each), and \cref{fig:supp_shapley_groups} shows the Shapley value of every input group.
Each model trains once per split with group dropout, in which every training sample keeps a random subset of the ten input groups, with its size drawn uniformly from 0 to 10, and hides the channels of the other groups.
The ten groups are the fire history, the ERA5-Land weather (18 channels), the fire-danger indices with the vapor pressure deficit (7), infrastructure with population and four distance channels (5), terrain (7), vegetation (4), reflectance (4), land surface temperature and emissivity (4), brightness temperature (4) and land cover (1).
The value of a subset is the patch PR-AUC under the FireMPC protocol with only its groups visible, and the exact Shapley values average over all $2^{10}=1{,}024$ subsets on a fixed random subset of 6{,}000 of the 15{,}000 temporal test samples and on all 5{,}222 test samples of the block and random split.
On all three splits, the share of the fire history and the brightness temperature falls from $\Delta t=1$ to $\Delta t=30$ for every model, and the share of the weather and the fire-danger indices rises.

\end{document}